\documentclass[letterpaper]{IEEEtran}
\usepackage{amsmath,amsfonts,amssymb}
\usepackage{algorithm}
\usepackage{algpseudocode}
\usepackage{array}
\usepackage{textcomp}
\usepackage{stfloats}
\usepackage{placeins}
\usepackage{url}
\usepackage{verbatim}
\usepackage{graphicx}
\usepackage{cite}
\usepackage{adjustbox}
\usepackage{marvosym}
\usepackage[table,dvipsnames]{xcolor}
\usepackage{multirow}
\usepackage[utf8]{inputenc}
\usepackage[T1]{fontenc}
\usepackage{booktabs}
\usepackage{nicefrac}
\usepackage{microtype}
\SetExpansion[context=references,stretch=20,shrink=30,step=5]{encoding=T1}{}
\usepackage{colortbl}
\usepackage{enumitem}
\usepackage{times}
\usepackage{tabularx}
\usepackage{rotating}
\usepackage{etoolbox}
\usepackage[normalem]{ulem}
\usepackage{stackengine}
\usepackage{makecell}
\usepackage{pifont}
\usepackage{bm}
\usepackage{tikz}
\usetikzlibrary{arrows.meta,positioning,shapes.geometric,fit,backgrounds,calc}

\newcommand{\system}{OmniNWM-fast}

\newcommand{\cmark}{\ding{51}}
\newcommand{\xmark}{\ding{55}}

\definecolor{lightgray}{gray}{0.93}
\definecolor{rowhl}{RGB}{236,244,255}

\renewcommand{\topfraction}{0.82}
\renewcommand{\dbltopfraction}{0.76}
\renewcommand{\bottomfraction}{0.55}
\renewcommand{\textfraction}{0.14}
\renewcommand{\floatpagefraction}{0.75}
\renewcommand{\dblfloatpagefraction}{0.75}
\newcommand{\parhead}[1]{\vspace{3.5pt}\noindent\textbf{#1}}
\newcommand{\parheadit}[1]{\vspace{3.5pt}\noindent\emph{#1}}

\usepackage[hidelinks,bookmarksnumbered]{hyperref}
\hypersetup{
  pdftitle={OmniNWM-fast: Real-Time Interactive 4D World Modeling for Autonomous Driving},
  pdfauthor={Bohan Li, Hongsi Liu, Shu Han, Baorui Peng, Hu Zhu, Yanqi Bao, Chao Ma, Xin Jin, Hao Zhao, Xiaokang Yang, Wenjun Zeng}
}
\begin{document}
\pagestyle{plain}

\title{OmniNWM-fast: Real-Time Interactive \\ 4D World Modeling for Autonomous Driving}

\author{Bohan Li$^{1,2}$, Hongsi Liu$^{1,3}$, Shu Han$^4$, Baorui Peng$^5$, Hu Zhu$^{1,6}$, Yanqi Bao$^7$,\\
Chao Ma$^2$, Xin Jin$^{1,9}$, Hao Zhao$^8$, Xiaokang Yang$^2$, and Wenjun Zeng$^{1,9}$\\[5pt]
\small $^1$Eastern Institute of Technology, Ningbo \quad $^2$Shanghai Jiao Tong University\\
\small $^3$University of Science and Technology of China \quad $^4$University of Wisconsin--Madison\\
\small $^5$The Hong Kong University of Science and Technology \quad $^6$The Hong Kong Polytechnic University\\
\small $^7$Department of Computer Science and Technology, Nanjing University \quad $^8$Tsinghua University\\
\small $^9$Ningbo Key Laboratory of Spatial Intelligence and Digital Derivative,\\
\small Ningbo Institute of Digital Twin, Eastern Institute of Technology, Ningbo\\[2pt]
\small Project page: \href{https://omninwm-fast.pages.dev/}{\textcolor{blue!65!black}{\texttt{https://omninwm-fast.pages.dev/}}}}

\maketitle
\thispagestyle{plain}

\begin{abstract}
Conventional driving world models synthesize video along a single ego trajectory, entangling how a physical scene evolves with how an observer or sensor inspects it. We present \system{}, a real-time interactive 4D driving world model that unifies action-controllable causal generation with online 4D scene reconstruction and lightweight 3D sensor prediction. Building on OmniNWM's joint multimodal latent space and canonical Pl\"ucker ray-map control, we distill the 50-step bidirectional generator into a few-step streaming causal model with a rolling key--value cache, using staged causal distillation to curb long-horizon drift across coupled modalities. To resolve the distribution--geometry tension in few-step multimodal distillation, we introduce geometry-protected Fr\'echet distance calibration in frozen image-structural feature space, applying asymmetric gradient projection to sharpen RGB appearance while preserving metric depth and semantic alignment. Decoupling scene evolution from visual and physical queries, each decoded frame incrementally updates a four-layer 4D Gaussian scene without per-scene optimization for continuous off-trajectory navigation and frozen-time (\emph{bullet-time}) inspection; a single-pass history-guided refiner completes disocclusions in real time, while a shared-encoder joint sensor head predicts 3D semantic occupancy and LiDAR returns using ego-motion-aligned temporal context. On nuScenes, map-free \system{} reaches 19.2\,FPS at four steps (31.5\,FPS at two steps) in eight-H100 RGB streaming and reduces long-horizon rollout FVD by 70.3\% relative to HD-map-conditioned OmniDreams. It further achieves 1.78\texttimes{} front-frustum occupancy IoU and 2.00\texttimes{} front LiDAR range recall over OmniDreams with monocular depth and semantic predictors, serves refined 4D viewpoint queries at 29\,Hz and joint sensor prediction at 90.6\,Hz on a single GPU, and transfers zero-shot across unseen nuPlan camera rigs.
\end{abstract}


% \newpage
% ==========================================================================
\section{Introduction}
\label{sec:intro}
% ==========================================================================

\begin{figure*}[!tp]
\centering
\includegraphics[width=\textwidth]{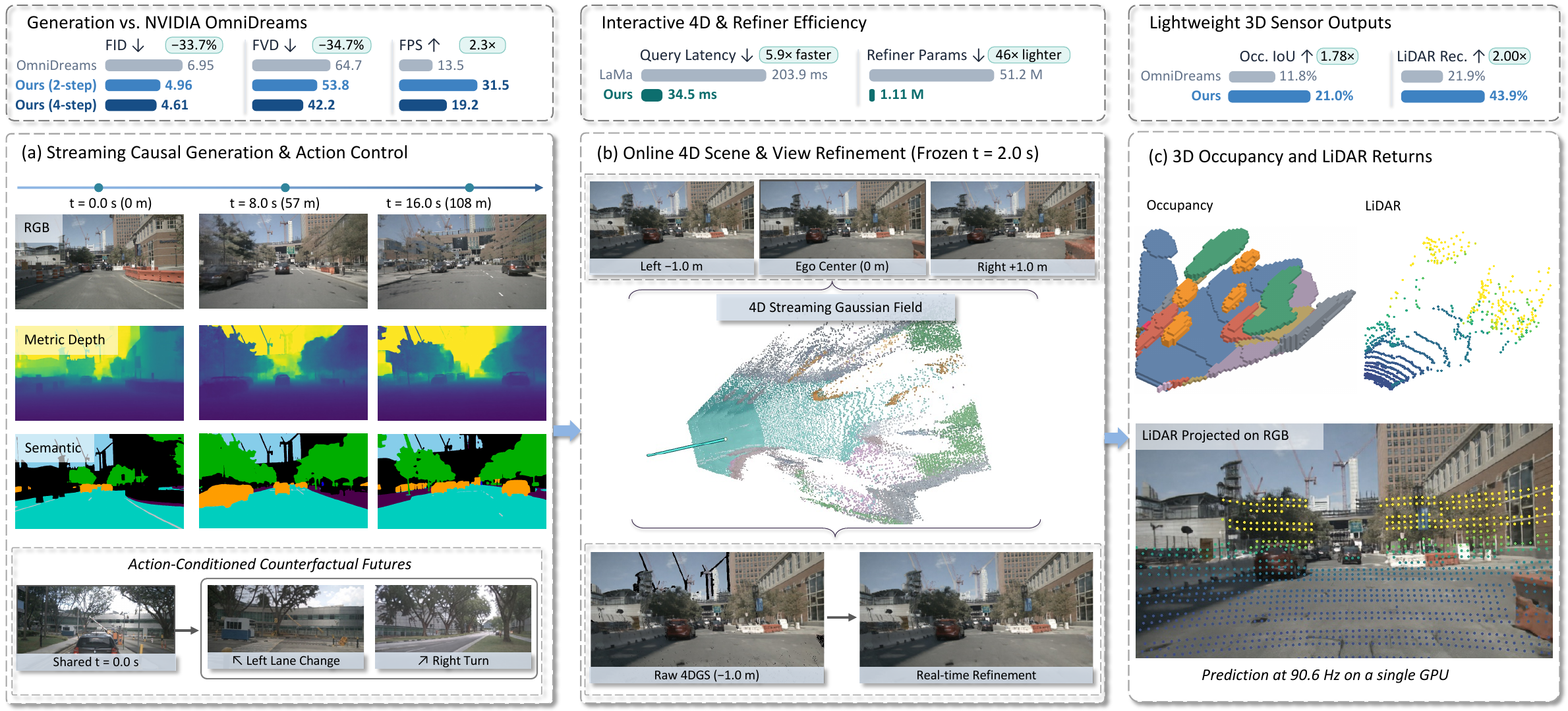}
\caption{\textbf{Overview of \system{} for real-time interactive 4D driving world modeling.} (a) Streaming causal generation forecasts front-camera RGB, metric depth, and semantics over 108\,m and under counterfactual maneuvers. (b) At a frozen timestamp ($t=2.0$\,s), the coupled 4D Gaussian scene supports lateral camera sweeps with real-time refinement. (c) Lightweight joint front-view 3D occupancy and LiDAR prediction. Top banners highlight gains over OmniDreams and LaMa (Section~\ref{sec:exp}).}
\label{fig:teaser}
\end{figure*}

\IEEEPARstart{A}{utonomous} driving systems rely on a persistent 3D scene representation as the ego vehicle moves through dynamic traffic. Spatiotemporal perception models aggregate multi-frame visual evidence into bird's-eye-view (BEV) features~\cite{li2025bevformerjournal} and semantic occupancy volumes~\cite{li2026hierarchical}, while generative simulators use occupancy to specify spatial scene structure~\cite{li2025scaling} and point-cloud pipelines reason over discrete range-sensor surfaces~\cite{guo2021pointcloud}. Most driving world models instead expose their predictions strictly as video along the commanded ego path~\cite{wang2024drivedreamer,gao2024magicdrive,gao2025vista,hu2024drivingworld,zhang2025epona}. This formulation entangles two distinct axes: \emph{how the physical world evolves over time} under ego actions, and \emph{how an observer or sensor queries that world}. Once synthesized, a forward-looking video cannot reveal what appears from a laterally shifted camera, what a frozen traffic instant looks like from a neighboring viewpoint, which 3D voxels are occupied, or where a LiDAR sweep would register a return. Figure~\ref{fig:teaser} illustrates this unified interactivity: online action commands steer the vehicle forward over 108\,m or along counterfactual maneuvers, while the coupled 4D Gaussian scene supports off-trajectory camera sweeps even at a frozen timestamp alongside 3D occupancy and LiDAR outputs.

In our conference work, OmniNWM~\cite{li2025omninwm}, we unified the state--action--reward triad by jointly synthesizing pixel-aligned panoramic RGB, semantics, and metric depth in a shared latent manifold, paired with normalized Pl\"ucker ray-maps for cross-rig trajectory control, structured panoramic forcing for long-horizon stability, and intrinsic 3D occupancy rewards for closed-loop planning. Transforming this 50-step offline generator into a \emph{real-time interactive 4D world model} faces two key challenges.

\begin{table*}[!tp]
\centering
\caption{Comparison of representative driving world models. R/S/D/O/L: RGB, 2D semantics, metric depth, 3D occupancy, and LiDAR; NFE/NVS/AR: function evaluations, novel-view synthesis, and autoregressive; ``$\sim$'': limited cross-rig transfer.}
\label{tab:capabilities}
\footnotesize\setlength{\tabcolsep}{3.6pt}
\begin{tabular}{lcccccc}
\toprule
Method & Modalities & Horizon (f) & Sampling (NFE) & Interactive 4D NVS & Action Control & Cross-Rig Transfer \\
\midrule
DriveGAN~\cite{kim2021drivegan} & R & 6 & GAN & \xmark & Waypoint & $\sim$ \\
DriveDreamer~\cite{wang2024drivedreamer} & R & 32 & 50 & \xmark & Velocity, Angle & $\sim$ \\
DriveDreamer-2~\cite{zhao2024drivedreamer2} & R & 32 & 50 & \xmark & Velocity, Angle & $\sim$ \\
MagicDrive-V2~\cite{gao2024magicdrivedit} & R & 60 & 50 & \xmark & Waypoint, Pose & $\sim$ \\
Vista~\cite{gao2025vista} & R & 24 & 50 & \xmark & Waypoint & $\sim$ \\
DrivingWorld~\cite{hu2024drivingworld} & R & 60 & AR Token & \xmark & Pose Token & $\sim$ \\
Epona~\cite{zhang2025epona} & R & 60 & 50 (AR) & \xmark & Trajectory & $\sim$ \\
UniScene~\cite{li2025uniscene} & R, O, L & 16 & 50 & \xmark & 3D Occupancy & \xmark \\
X-Scene~\cite{yang2025xscene} & R, O & 16 & 50 & Static 3DGS & Layout / Text & \xmark \\
OmniDreams~\cite{basant2026omnidreams} & R & AR rollout & 2 & \xmark & Pose + HD map & \xmark \\
DiST-4D~\cite{guo2025dist4d} & R, D & 17 & 50 & Offline NVS & Pose & $\sim$ \\ \midrule
OmniNWM (ECCV'26)~\cite{li2025omninwm} & R, S, D, O & 241+ & 50 & \xmark & Norm. Pl\"ucker Ray & \cmark \\
\rowcolor{rowhl}
\textbf{\system{}} & \textbf{R, S, D, O, L} & \textbf{241+} & \textbf{4/2 (Causal)} & \textbf{Streaming 4D + Bullet-Time} & \textbf{Norm. Pl\"ucker Ray} & \textbf{\cmark} \\
\bottomrule
\end{tabular}
\end{table*}

\parheadit{Bidirectional Video vs.\ Causal Streams.}
Bidirectional diffusion must observe an entire future trajectory before producing frames and requires dozens of denoising steps per clip, preventing interactive closed-loop simulation. Compressing a multimodal world model into a few-step causal generator introduces two coupled failure modes. First, autoregressive rollout exposes the student to its own imperfect history, leading to accumulating exposure bias over 10--16\,s horizons. Second, multimodal distillation faces a \emph{distribution--geometry tension}: score-matching distillation stabilizes long-horizon structure in a few steps yet softens high-frequency street textures, whereas applying standard video distribution losses, such as I3D Fr\'echet distance (FD), improves global visual statistics at the expense of paired metric depth and semantic alignment in the shared latent space.

\parheadit{Fixed Trajectories vs.\ Queryable 4D Space.}
Even fast 2D generation leaves geometry locked to the source camera trajectory. Lifting predicted RGB-D frames online into a 4D scene without per-scene optimization introduces geometric artifacts when the camera moves off-trajectory: naive multi-frame blending blurs road markings, moving vehicles leave ghosted trails across timestamps, and lateral parallax exposes wide disoccluded holes and image-border gaps. Moreover, a practical driving simulator must support perception and planning alongside visual rendering; directly back-projecting monocular depth yields neither complete 3D semantic occupancy nor accurate sensor-level LiDAR returns.

We address both challenges with \system{}, an interactive 4D driving world framework that unifies action-controllable causal generation with online 4D scene reconstruction (Table~\ref{tab:capabilities}). On the generation side, we convert the multimodal diffusion transformer (MMDiT) into a block-wise causal generator with a rolling key--value (KV) cache, preserving OmniNWM's canonical Pl\"ucker ray-map control so ego motion can be controlled online frame by frame. A four-stage pipeline reduces sampling from 50 steps to 2--4 steps over 16\,s rollouts. Because image-structural ConvNeXt features align better with conditional driving appearance than action-recognition I3D features, we resolve gradient conflicts via asymmetric gradient projection in the shared representation, sharpening RGB while preserving metric depth and semantics.

In parallel, each decoded frame updates a four-layer 4D Gaussian scene that decouples logical scene time from query camera pose, allowing users to steer the ego vehicle while concurrently moving the observer off-trajectory or pausing for \emph{bullet-time} inspection. A compact single-pass refiner reprojects verified static history to complete disocclusions and wide lateral boundaries, while a lightweight joint front-view sensor head pairs a shared visual encoder with ego-motion-aligned temporal history to predict 3D occupancy and LiDAR returns.

\parheadit{Contributions.}
We extend OmniNWM~\cite{li2025omninwm}, our offline 50-step bidirectional video generator, to support real-time control and free-viewpoint queries. We retain its joint multimodal latent representation and canonical Pl\"ucker ray-map control and make three contributions:
\begin{enumerate}[leftmargin=1.4em,itemsep=2pt,topsep=3pt]
\item \textbf{Action-controlled real-time streaming multimodal generation.} We adapt the 50-step bidirectional RGB--depth--semantic generator into a 2--4 step streaming causal world model combining constant-memory rolling KV caching (with fused clean-KV refresh) and relative Pl\"ucker ray conditioning for online cross-rig control. Our staged ODE-free distillation curbs cross-modal long-horizon drift via on-policy rollout supervision with dual-window VAE boundary handoff, periodic real-data anchoring, and two-step trajectory distillation.\looseness-1
\item \textbf{Geometry-protected multimodal FD calibration.} To resolve the distribution--geometry tension in few-step multimodal distillation, we replace action-oriented I3D features with frozen image-structural ConvNeXt-tiny features backed by a FIFO queue, and apply FD-primary asymmetric gradient projection with norm capping at the shared hidden representation to sharpen RGB appearance while preserving metric depth and semantic alignment.
\item \textbf{Online 4D scene reconstruction, refinement, and joint 3D sensor prediction.} We decouple scene evolution from visual and physical queries by coupling the generated stream to an online four-layer 4D Gaussian field with a compact single-pass causal history-guided refiner (supporting off-trajectory navigation and paused \emph{bullet-time} inspection) alongside a lightweight shared-encoder joint front-view sensor head that predicts 3D semantic occupancy and polar LiDAR returns via ego-motion-aligned temporal context.
\end{enumerate}
Interactive demos and code are available on our project page at \url{https://omninwm-fast.pages.dev/}.

% ==========================================================================
\section{Related Work}
\label{sec:related}
% ==========================================================================

\subsection{Driving World Models and Spatial Control}
DriveGAN~\cite{kim2021drivegan} learns to change the simulated drive in response to actions. BEVGen and BEVControl specify where road elements appear through a bird's-eye layout~\cite{swerdlow2024bevcontrol,yang2023bevcontrol}. DriveDreamer and its successor extend structured control to video~\cite{wang2024drivedreamer,zhao2024drivedreamer2}. Drive-WM and Panacea forecast visual observations along a drive~\cite{wang2024drivewm,wen2024panacea}, while MagicDrive and MagicDrive-V2 use scene geometry to control road layout and object placement~\cite{gao2024magicdrive,gao2024magicdrivedit}.
Long rollouts require a generator to follow the commanded motion and preserve the scene as it changes. Vista, GEM, and GeoDrive study control over ego motion~\cite{gao2025vista,hassan2025gem,chen2025geodrive}. DrivingWorld and Epona generate successive observations autoregressively~\cite{hu2024drivingworld,zhang2025epona}, and Orbis studies how prediction errors accumulate over longer horizons~\cite{mousakhan2025orbis}. OmniDreams~\cite{basant2026omnidreams} adapts Cosmos for real-time autoregressive generation, conditioning on an initial image, text, projected HD maps, and trajectory poses.

DriveArena evaluates driving policies in closed-loop simulation~\cite{yang2025drivearena}, while WorldLens evaluates the predictions of driving world models~\cite{liang2025worldlens}. We focus on what a simulator can recover from a predicted drive. Given the same ego trajectory, we compare the geometry and semantics predicted jointly by OmniNWM~\cite{li2025omninwm} and its successors with estimates obtained from generated RGB. We also vary the observation pose at a fixed prediction time to test whether the model can render the same traffic from another viewpoint.

\subsection{Multimodal Sensor and 3D Scene Generation}
A voxel can be occupied even when no laser return reaches the sensor from that location. Semantic scene completion infers such hidden surfaces using multiscale voxel features~\cite{roldao2020lmscnet}. The resulting shape priors can also guide the segmentation of sparse LiDAR sweeps~\cite{yan2021js3cnet}. MonoScene lifts a single image into a scene volume~\cite{cao2022monoscene}, while TPVFormer and SparseOcc explore alternative representations for camera-based occupancy prediction~\cite{huang2023tpvformer,tang2024sparseocc}. Our earlier work uses stereo correspondences to constrain geometry~\cite{li2024bridging}. HTCL and Hi-SOP exploit changes in visibility across time~\cite{li2024htcl,li2026hierarchical}.
Occupancy plays two roles in driving world models. OccWorld forecasts how occupied space evolves~\cite{zheng2023occworld}, and OccGen learns a generative model of 3D occupancy~\cite{wang2024occgen}. In the other direction, WoVoGen and OccScene use scene volumes to guide image synthesis~\cite{lu2023wovogen,li2025occscene}. UniScene uses occupancy to coordinate camera and LiDAR synthesis~\cite{li2025uniscene,li2025scaling}. X-Scene links scene layout to controllable generation~\cite{yang2025xscene}.
DiST-4D and Genesis study geometric and cross-modal consistency~\cite{guo2025dist4d,guo2025genesis}. UniFuture and HERMES combine future generation with scene understanding~\cite{liang2026unifuture,zhou2025hermes}. We build on the aligned RGB, depth, and semantic predictions of OmniNWM~\cite{li2025omninwm}. The occupancy decoder accumulates temporal evidence across frames, while the polar LiDAR decoder incorporates prior static returns to predict the current sweep.

\subsection{Few-Step Causal Video Generation}
Flow matching~\cite{lipman2023flow} and diffusion transformers~\cite{esser2024scaling,kong2024hunyuanvideo} provide the basis for our video generator. Progressive distillation~\cite{salimans2022progressive}, consistency models~\cite{song2023consistency,luo2023lcm}, and distribution matching distillation~\cite{yin2024dmd} reduce the number of sampling steps. AnyFlow~\cite{gu2026anyflow} learns a flow map over finite time intervals. We use this formulation to initialize our few-step generator.
A fast sampler must also remain stable when its own predictions become the context for the next frame. Scheduled sampling~\cite{bengio2015scheduled} exposes a sequence model to its own outputs during training. Diffusion Forcing~\cite{chen2025diffusionforcing} assigns different noise levels to sequence elements, while Self Forcing~\cite{huang2025selfforcing} trains on autoregressive rollouts. In a driving simulator, a depth error can persist in the reconstructed scene after the source frame leaves the generator's context.
Representation-space Fr\'echet losses~\cite{yang2026representation} provide a distributional objective for visual refinement. In a joint generator, the update that sharpens RGB can conflict with depth and semantic supervision. Drawing on gradient surgery~\cite{yu2020gradient}, we retain the visual gradient and project out the conflicting component of the auxiliary gradient at the shared representation.

\subsection{Camera Control and Streaming Reconstruction}
Video diffusion models can learn camera control from pose or ray conditions~\cite{bahmani2024vd3d,he2024cameractrl,he2025cameractrl,xu2024camco} or incorporate it at inference~\cite{hou2024training}. MotionCtrl separates camera motion from object motion~\cite{wang2024motionctrl}, and ReCamMaster changes the camera path of a source video~\cite{bai2025recammaster}. Camera representations include rays and relative positional encodings~\cite{zhang2024cameras,li2025cameras}. PosePilot uses depth to supervise pose control~\cite{jin2025posepilot}.
Repeated viewpoint queries can instead share an explicit scene. Structure from motion estimates camera poses and sparse geometry~\cite{schonberger2016structure}. NeRF and 3D Gaussian splatting (3DGS) fit scene representations that support novel views~\cite{mildenhall2020nerf,kerbl2023gaussian}. LVSM and RayZer learn view synthesis directly~\cite{jin2024lvsm,jiang2025rayzer}, while Rig3R conditions reconstruction on the camera rig~\cite{li2025rig3r}. HUGSIM and Neural Atlas Graphs separate moving objects from their surroundings~\cite{zhou2024hugsim,schneider2025atlas}. CoDa-4DGS and AD-GS model motion and deformation in dynamic driving scenes~\cite{song2025coda,xu2025ad}.
DreamDrive and InfiniCube use generative models to construct dynamic driving scenes~\cite{mao2024dreamdrive,lu2025infinicube}. STAG-1 and Wanderland connect video generation with spatial simulation~\cite{wang2024stag,liu2025wanderland}. ReconDreamer and its successor couple restoration with reconstruction~\cite{ni2025recondreamer,zhao2025recondreamer++}. Driving view synthesis along free-form trajectories~\cite{yang2025drivingview} highlights a recurring problem. A lateral shift exposes regions that were hidden in the source frame. Image inpainting can fill these gaps from the surrounding pixels~\cite{bertalmio2000inpainting,telea2004image,suvorov2022lama}. Our streaming mapper first reprojects earlier observations of the exposed surfaces, then refines the remaining gaps in a single pass.

\section{Methodology}
\label{sec:method}
% ==========================================================================

\begin{figure*}[!tp]
\centering
\includegraphics[width=\textwidth]{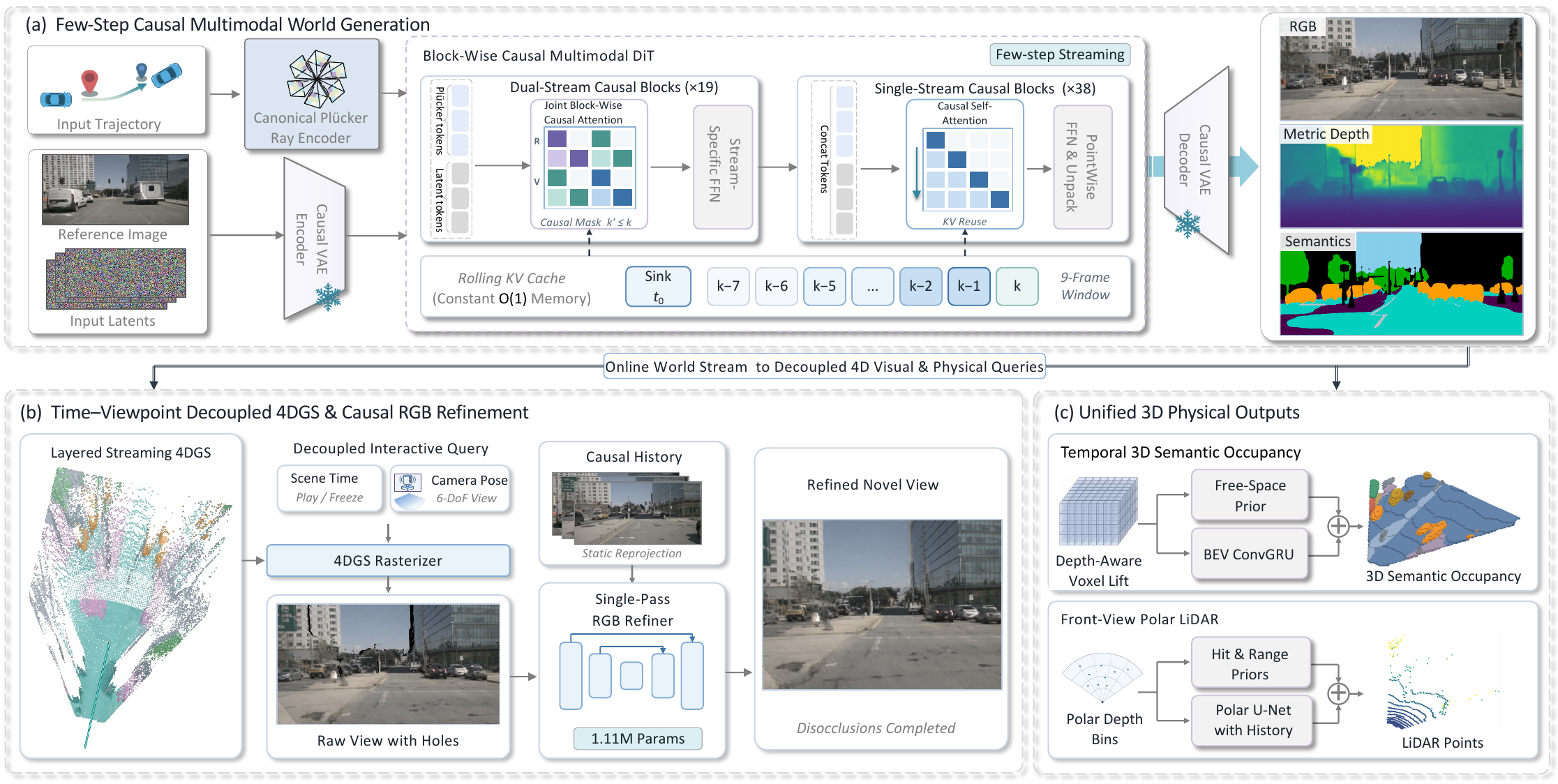}
\caption{\textbf{Overall architecture of \system{}.} (a) \emph{Few-step causal generation:} Canonical Pl\"ucker ray tokens steer a block-wise causal MMDiT with a nine-position rolling KV cache to synthesize synchronized RGB, metric depth, and semantics. (b) \emph{Decoupled 4DGS and refinement:} Decoded frames update a four-layer 4D Gaussian scene for free-viewpoint and frozen-time queries, refined in a single pass via reprojected static history. (c) \emph{Unified 3D outputs:} A shared-encoder sensor head predicts front-view 3D semantic occupancy and polar LiDAR returns.}
\label{fig:framework}
\end{figure*}

Figure~\ref{fig:framework} traces one decoded frame through the system. The trajectory-conditioned generator produces a synchronized front-camera stream (Sections~\ref{sec:formulation} and~\ref{sec:generation}). A camera query selects a time and pose in the accumulated field (Section~\ref{sec:recon_refine}); the sensor branches use the calibrated frames to predict occupancy and LiDAR returns (Section~\ref{sec:sensor_readouts}).

\subsection{Unified 4D World Formulation}
\label{sec:formulation}

\noindent\textbf{Joint Latent and Canonical Ray Control.}
Following OmniNWM~\cite{li2025omninwm}, we model synchronized appearance, geometry, and semantics within a shared latent manifold so that cross-modal gradients stay coupled at pixel resolution. At scene timestamp $t$, let $\mathbf{x}_t = (\mathbf{I}_t, \mathbf{D}_t, \mathbf{M}_t)$ denote the RGB image, metric depth map, and 2D semantic map. A shared pretrained 3D causal variational autoencoder (VAE) encoder $\mathcal{E}$~\cite{kong2024hunyuanvideo} encodes RGB, normalized depth $\phi(\mathbf{D})$, and palette-colorized semantics $\operatorname{color}(\mathbf{M})$ independently and concatenates them along the channel dimension:
{\small\begin{equation}
\mathbf{z} = \mathrm{cat}_{C}\!\big[\mathcal{E}(\mathbf{I}),\,\mathcal{E}(\phi(\mathbf{D})),\,\mathcal{E}(\mathrm{color}(\mathbf{M}))\big] \in \mathbb{R}^{48{\times}K{\times}h{\times}w},
\label{eq:latent}
\end{equation}}
where $K$ indexes temporally compressed latent blocks. To control ego motion across differing camera intrinsics and enable zero-shot transfer across rigs and datasets~\cite{li2025omninwm}, we encode each pixel center $\mathbf{u} = [u{+}0.5, v{+}0.5, 1]^\top$ as a canonical Pl\"ucker ray:\looseness-1
\begin{equation}
\mathbf{d}(\mathbf{u}) = \frac{\mathbf{R}\mathbf{K}^{-1}\mathbf{u}}{\|\mathbf{R}\mathbf{K}^{-1}\mathbf{u}\|_2}, \quad
\mathbf{a}(\mathbf{u}) = [\mathbf{o}{\times}\mathbf{d}(\mathbf{u});\,\mathbf{d}(\mathbf{u})] \in \mathbb{R}^6,
\label{eq:plucker}
\end{equation}
where $\mathbf{K}$ denotes camera intrinsics, $\mathbf{R} = \Delta\mathbf{R}_k\mathbf{R}_{ec,k}$ composes inter-block ego rotation with camera-to-ego orientation, and $\mathbf{o} = \Delta\mathbf{t}_k$ canonicalizes the ray origin to the relative inter-block ego translation in the preceding ego frame (omitting mounting offset for generator conditioning). This preserves metric scale across unbounded streaming horizons, while full 6-DoF camera-to-world extrinsics $\mathbf{T}_{wc,t} = (\mathbf{R}_{wc,t}, \mathbf{c}_t)$ anchor 3D scene reconstruction.

\parhead{Decoupling Scene Evolution from Queries.}
We factorize generation causally over latent blocks $k = 1, \dots, K$:
\begin{equation}
p_\theta(\mathbf{z}_{1:K} \mid c, \mathbf{a}_{1:K}) = \prod_{k=1}^{K} p_\theta(\mathbf{z}_k \mid \mathbf{z}_{<k}, c, \mathbf{a}_{\le k}),
\label{eq:causal}
\end{equation}
given reference observation $c$ and causal actions $\mathbf{a}_{\le k}$. As the streaming VAE decodes each block into ordered multimodal frames $\{\mathbf{x}_{t_j}\}$, an incremental mapper updates and commits a time-indexed 4D scene state $\mathcal{M}_{t_j}$. Any observer or downstream agent can then query a committed timestamp $t^\ast \le t_j$ from a free-viewpoint virtual camera $\pi = (\mathbf{K}_\pi, \mathbf{T}_{wc,\pi})$ or request 3D sensor outputs:
\begin{align}
\mathcal{M}_{t_j} &= \mathcal{F}\!\left(\mathcal{M}_{t_{j-1}},\, \mathbf{x}_{t_j},\, \mathbf{K}_{t_j},\, \mathbf{T}_{wc,t_j}\right), \label{eq:map_update}\\
\hat{\mathbf{I}}(t^\ast, \pi) &= \mathcal{G}_{\mathrm{ref}}\!\left(\mathcal{R}(\mathcal{M}_{t^\ast}, \pi),\, \mathcal{H}_{<t^\ast}(\pi)\right), \label{eq:query_render}\\
(\mathbf{O}_{t_j},\mathbf{L}_{t_j},S_j)
&= g_{\mathrm{sens}}(\mathbf{x}_{t_j},\mathbf{C}_{t_j},S_{j-1}). \label{eq:sensor_interface}
\end{align}
The sensor state $S_j$ retains pose-aligned features, occupancy logits, and static returns (Section~\ref{sec:sensor_readouts}). Advancing $t^\ast$ while steering $\pi$ yields continuous off-trajectory navigation; holding $t^\ast$ fixed while sweeping $\pi$ performs \emph{bullet-time} inspection of a frozen traffic instant; and $(\mathbf{O}_{t_j}, \mathbf{L}_{t_j})$ expose aligned volumetric occupancy and LiDAR returns under sensor calibration $\mathbf{C}_{t_j}$.

\subsection{Few-Step Causal Generation and Calibration}
\label{sec:generation}

\noindent\textbf{Causal MMDiT and Rolling KV Cache.}
We adapt OmniNWM's dual-stream/single-stream MMDiT backbone for streaming synthesis by replacing bidirectional temporal attention with a \emph{block-wise causal mask}: visual and Pl\"ucker ray tokens within latent block $k$ attend strictly to preceding blocks $\{1, \dots, k-1\}$ and intra-block positions in $k$. During inference, a nine-position rolling KV cache retains one initial conditioning sink frame, seven recent history frames, and the current block, keeping per-step memory and compute constant over arbitrarily long horizons; after denoising each block (2--4 NFE), a clean-KV refresh pass updates the history cache and can be fused with the first denoising step of the next block.\looseness-1

\begin{figure*}[!t]
\centering
\includegraphics[width=\textwidth]{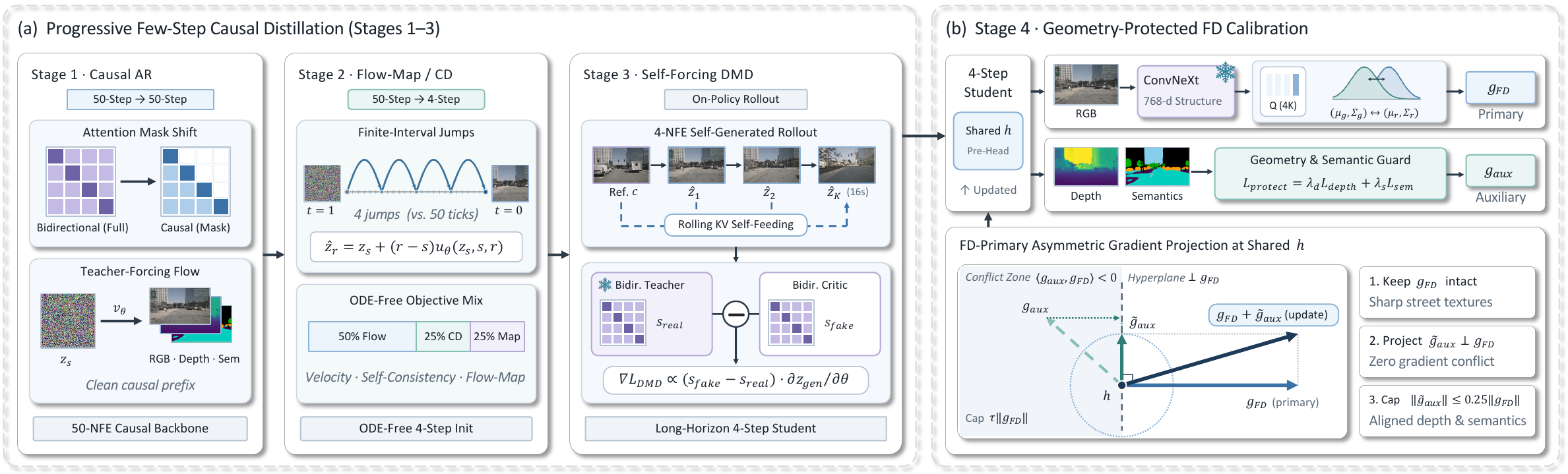}
\caption{\textbf{Four-stage causal distillation and geometry-protected FD calibration.} (a) Stages 1--3 convert the 50-step bidirectional OmniNWM teacher into a few-step causal student via flow-matching adaptation, flow-map/consistency initialization, and self-forcing asymmetric DMD. (b) Stage 4 sharpens RGB in frozen ConvNeXt-tiny feature space while projecting conflicting depth/semantic gradients orthogonally at shared representation $\mathbf{h}$.}
\label{fig:training_pipeline}
\end{figure*}

\parhead{Few-Step Causal Distillation (Stages 1--3).}
Simultaneously changing attention causality, reducing denoising steps from 50 to 2--4, and correcting autoregressive exposure bias destabilizes single-stage training. We therefore stage the transition (Fig.~\ref{fig:training_pipeline}):
\begin{itemize}[leftmargin=1.2em,itemsep=2pt,topsep=2pt]
\item \emph{Stage 1 (Causal Autoregressive Adaptation):} Initialized from the single-view bidirectional OmniNWM teacher, the causal MMDiT is fine-tuned with teacher-forcing rectified flow matching~\cite{lipman2023flow} across the coupled RGB, metric depth, and semantic channels.
\item \emph{Stage 2 (Flow-Map / Causal Consistency Initialization):} To establish few-step sampling directly from ground-truth latents, we learn finite-interval velocity transitions $u_\theta(\mathbf{z}_s, s, r; c_k)$ over diffusion times $0 \le r \le s \le 1$:
\begin{equation}
\widehat{\mathbf{z}}_r = \mathbf{z}_s + (r - s)\,u_\theta(\mathbf{z}_s, s, r; c_k),
\label{eq:flowmap}
\end{equation}
combining velocity regression, self-consistency, and flow-map targets~\cite{gu2026anyflow,song2023consistency} under clean causal context.
\item \emph{Stage 3 (Self-Forcing Asymmetric DMD):} Because teacher forcing leaves the student vulnerable to error accumulation during inference, we unroll the four-step causal student on-policy for 65 frames (17 latent blocks) via its rolling KV cache, retaining network gradients at one randomly sampled denoising step shared across blocks while propagating gradients straight-through subsequent stop-gradient Euler updates. We match the rollout distribution against the \emph{frozen bidirectional teacher} $s_{\mathrm{real}}$ using a trainable bidirectional critic $s_{\mathrm{fake}}$~\cite{yin2024dmd,huang2025selfforcing}:
\begin{equation}
\nabla_\theta \mathcal{L}_{\mathrm{DMD}} \propto \mathbb{E}_{t,\epsilon}\!\left[\left(s_{\mathrm{fake}}(\tilde{\mathbf{z}}_t, t) - s_{\mathrm{real}}(\tilde{\mathbf{z}}_t, t)\right) \frac{\partial \mathbf{z}_{\mathrm{gen}}}{\partial \theta}\right],
\label{eq:dmd}
\end{equation}
normalized per sample as in~\cite{yin2024dmd}. To score 65-frame rollouts with the 33-frame bidirectional teacher, we split each rollout into two overlapping 33-frame windows linked by a VAE decode--re-encode boundary handoff, and interleave a periodic real-data flow-map anchor every ten generator steps to stabilize training (Supplementary Section~\ref{s:distillation}). Matching the joint multimodal rollout distribution to a bidirectional teacher encourages long-horizon temporal stability and cross-modal consistency.
\end{itemize}

\parhead{Stage 4: Geometry-Protected FD Calibration.}
Score-matching distillation achieves stable few-step rollouts, yet subtle high-frequency softening often remains in fine road textures and object edges. Optimizing a feature-space FD objective~\cite{yang2026representation} on decoded RGB recovers sharper street appearance, but exposes two issues in multimodal generation: (i) standard video backbones such as I3D emphasize action-recognition statistics rather than spatial street structure, harming paired conditional fidelity; and (ii) pure RGB distribution matching creates a \emph{distribution--geometry tension} that drifts jointly predicted metric depth and semantics in the shared latent space.

We resolve both issues with \emph{Geometry-Protected Multimodal FD Calibration}. First, we replace I3D with a frozen ImageNet-pretrained ConvNeXt-tiny~\cite{liu2022convnext} encoder $\psi(\cdot)$, whose image-structural representation directly captures local edges, surface textures, and scene layout. Combining current rollout features with a detached first-in, first-out (FIFO) feature queue $\mathcal{Q}$ yields empirical moments $(\boldsymbol{\mu}_g, \boldsymbol{\Sigma}_g)$ matched against real nuScenes training moments $(\boldsymbol{\mu}_r, \boldsymbol{\Sigma}_r)$:
\begin{equation}
\mathcal{L}_{\mathrm{FD}} = \left\|\boldsymbol{\mu}_g - \boldsymbol{\mu}_r\right\|_2^2 + \operatorname{Tr}\!\left(\boldsymbol{\Sigma}_g + \boldsymbol{\Sigma}_r - 2(\boldsymbol{\Sigma}_g \boldsymbol{\Sigma}_r)^{1/2}\right).
\label{eq:fd}
\end{equation}
Second, we pair $\mathcal{L}_{\mathrm{FD}}$ with a multimodal geometry-protection loss $\mathcal{L}_{\mathrm{protect}} = \lambda_d \mathcal{L}_{\mathrm{depth}} + \lambda_s \mathcal{L}_{\mathrm{sem}}$ and resolve gradient conflicts directly at the final shared MMDiT hidden representation $\mathbf{h}$ prior to modality projection. Letting $\mathbf{g}_{\mathrm{FD}} = \nabla_{\mathbf{h}}\mathcal{L}_{\mathrm{FD}}$ and $\mathbf{g}_{\mathrm{aux}} = \nabla_{\mathbf{h}}\mathcal{L}_{\mathrm{protect}}$, we apply \emph{FD-primary asymmetric gradient projection}:
\begin{equation}
\tilde{\mathbf{g}}_{\mathrm{aux}} =
\begin{cases}
\mathbf{g}_{\mathrm{aux}} - \dfrac{\langle \mathbf{g}_{\mathrm{aux}}, \mathbf{g}_{\mathrm{FD}} \rangle}{\|\mathbf{g}_{\mathrm{FD}}\|_2^2 + \varepsilon}\mathbf{g}_{\mathrm{FD}}, & \langle \mathbf{g}_{\mathrm{aux}}, \mathbf{g}_{\mathrm{FD}} \rangle < 0, \\[6pt]
\mathbf{g}_{\mathrm{aux}}, & \text{otherwise},
\end{cases}
\label{eq:grad_proj}
\end{equation}
with auxiliary norm capping $\|\tilde{\mathbf{g}}_{\mathrm{aux}}\|_2 \le \tau \|\mathbf{g}_{\mathrm{FD}}\|_2$. This asymmetric projection preserves the primary ConvNeXt FD visual-sharpening direction while incorporating compatible depth and semantic gradients, empirically mitigating interference between appearance calibration and multimodal alignment. To obtain our fastest two-step variant (NFE\,=\,2), we further distill the calibrated four-step student via two-step trajectory distillation combined with checkpoint weight averaging and hard-case resampling on high-speed and sharp-turn segments (Supplementary Section~\ref{s:calibration}).

\subsection{Decoupled 4DGS and Causal Refinement}
\label{sec:recon_refine}

\noindent\textbf{Layered Streaming 4D Gaussian Scene.}
Each decoded frame $(\mathbf{I}_t, \mathbf{D}_t, \mathbf{M}_t)$ lifts valid non-sky pixels with metric depth $d = \mathbf{D}_t(\mathbf{u})$ into world space via $\mathbf{X} = \mathbf{R}_{wc,t}(d\mathbf{K}_t^{-1}[\mathbf{u}, 1]^\top) + \mathbf{c}_t$ to populate a four-layer 4D scene representation. To reject depth-discontinuity artifacts online, candidates are weighted by an analytic reliability score combining relative depth gradient $g$, inverse-quadratic range decay, and causal surface-order agreement $\eta$:
\begin{equation}
w(\mathbf{u}) = \exp(-25 g)\,\operatorname{clip}\!\left(\frac{1}{1+(d/60)^2}, 0.25, 1\right)\eta.
\label{eq:reliability}
\end{equation}

Naively averaging all lifted frames into a single static 3DGS field creates two immediate artifacts: repeated reprojections blur crisp textures, and moving vehicles smear into ghosted trails. We address these artifacts by partitioning the scene $\mathcal{M}_t$ into four layers:
\begin{enumerate}[leftmargin=1.4em,itemsep=1pt,topsep=2pt]
\item \textbf{Persistent static geometry:} Voxel-aggregated, surface-aligned static Gaussians oriented by local depth normals accumulate reusable 3D background geometry across the entire rollout.
\item \textbf{Recent pixel-aligned fine appearance:} A bounded bank of recent static keyframes supplies dense camera-aligned pixel-level Gaussians to preserve crisp local textures and road markings. Historical primitives falling onto surfaces already explained by the current frame are suppressed, whereas geometry behind the current surface or outside its frustum stays active to fill disocclusions; spatial view selection uses footprint, recency, and hysteresis to prevent flicker.
\item \textbf{Time-indexed dynamic layer:} Dynamic classes (vehicles, pedestrians, cyclists) are indexed strictly by timestamp $t$ rather than merged into static storage, preventing ghosting.
\item \textbf{Distant sky shell:} Sky pixels form an independent far-field appearance shell for consistent rotational parallax.
\end{enumerate}
Given any query $(t^\ast, \pi)$, GPU rasterization combines the static scene accumulated through $t^\ast$ with the dynamic layer exclusively at $t^\ast$, returning raw RGB $\mathbf{I}_0$, metric depth $\mathbf{D}_0$, semantics $\mathbf{M}_0$, opacity $a$, surface normals, and binary hole mask $H$.\looseness-1

\parhead{History-Guided Single-Pass Refinement.}
When $\pi$ shifts laterally off the ego trajectory, rasterization exposes both interior disocclusions and elongated image-border gaps. Instead of relying on 2D inpainting alone, we project earlier frames ($t < t^\ast$) into $\pi$ using their predicted depths and poses. Only static, non-sky pixels satisfying visibility, semantic agreement, and depth consistency survive, producing historical RGB $\mathbf{I}_H$, validity $V$, and multi-source consensus $c$. Any projected pixel originating from a past dynamic object triggers a binary \emph{dynamic veto} $v_d$, suppressing ghosted reappearance of departed vehicles in vacated road regions and giving veto-filtered validity $v = V(1 - v_d)$.

We concatenate the rendered geometry, semantics, hole mask, historical evidence, and pixel uncertainty $u_0$ into a 27-channel input tensor for a compact single-pass encoder--decoder (Supplementary Section~\ref{s:refiner_input}). With effective uncertainty $u = \max\{u_0, 0.25(1 - v)\}$, the network predicts a completion candidate $\mathbf{I}_N$, a copy gate logit $g$, and a visible-pixel residual $(\mathbf{r}, q)$:\looseness-1
\begin{align}
\gamma &= \operatorname{sigmoid}(g)\,v\,(0.25 + 0.75c), \label{eq:copy_gate}\\
\boldsymbol{\delta} &= \tanh(\mathbf{r})\operatorname{sigmoid}(q)\,b(u), \label{eq:bounded_res}
\end{align}
where $b(u) = (8 + 24\operatorname{clip}(u, 0, 1))/255$ bounds visible-pixel edits proportionally to uncertainty. The displayed image is computed in three cases:
\begin{equation}
\hat{\mathbf{I}} = \begin{cases}
\gamma \mathbf{I}_H + (1 - \gamma)\mathbf{I}_N, & H = 1, \\
\operatorname{clip}(\mathbf{I}_0 + \boldsymbol{\delta}, 0, 1), & H = 0,\; u \ge 0.05, \\
\mathbf{I}_0, & H = 0,\; u < 0.05.
\end{cases}
\label{eq:refiner_piecewise}
\end{equation}
Inside holes, consensus-weighted causal history is reused directly (falling back to weight $0.25\operatorname{sigmoid}(g)$ when only single-source valid history is available) while learned completion fills unobserved space; uncertain visible pixels receive bounded seam correction, and reliable regions remain untouched. To restore crisp road and facade micro-texture inside completed holes without shifting low-frequency color, a 10.9\,K-parameter \emph{band-pass texture head} (BP Tex., bringing the refiner from 1.10\,M to 1.11\,M parameters) takes the base refined RGB, hole mask, and valid reprojected history, extracts a zero-mean high-frequency residual via $9\times 9$ average-pool subtraction, and adds it strictly inside $H$ (Supplementary Section~\ref{s:refiner_training}). Refinement operates only in display image space, keeping the underlying 4D metric geometry intact.

\parhead{Wide-Boundary and Temporal Supervision.}
Because off-trajectory parallax routinely creates wide side-strip and wedge gaps, we train the refiner on native captured RGB using a boundary-expanded degradation suite covering local holes, rendering jitter, degraded history, and wide single-side, slanted-wedge, and opposing-side border masks across 10--60\% image areas. Alongside masked Charbonnier, gradient, and SSIM image losses, we supervise consecutive training pairs $(s, t)$ with a static temporal residual loss over valid static warp correspondences $\Omega$:
\begin{equation}
\mathcal{L}_{\mathrm{temp}} = \left\langle \rho\!\left[(\hat{\mathbf{I}}_t - \mathcal{W}_{s\to t}\hat{\mathbf{I}}_s) - (\mathbf{I}_t^{\mathrm{gt}} - \mathcal{W}_{s\to t}\mathbf{I}_s^{\mathrm{gt}})\right] \right\rangle_{\Omega},
\label{eq:temp_loss}
\end{equation}
where $\rho(e) = \sqrt{e^2 + 10^{-6}}$ and $\mathcal{W}_{s\to t}$ warps via input-derived geometry. The loss penalizes deviations from the observed temporal residual, allowing lighting to vary across frames.

\subsection{Joint Front-View Occupancy and LiDAR Prediction}
\label{sec:sensor_readouts}

Semantic occupancy describes which 3D voxels contain a surface, including regions behind occluders, whereas a LiDAR return further depends on line-of-sight ray visibility. Rather than running separate heavy backbones for these two modalities, our lightweight joint sensor head (26.96\,M parameters, distilled from a larger sensor teacher) extracts shared multimodal representations to drive a Cartesian occupancy branch and a polar LiDAR branch concurrently (Fig.~\ref{fig:framework}(c)). Specifically, a truncated eight-block DINOv3 ViT-S+/16 encoder~\cite{simeoni2025dinov3} extracts semantic context from RGB, while a parallel high-resolution branch encodes RGB, metric depth, and semantics to preserve fine object boundaries. Sky pixels and invalid depths are masked prior to 3D lifting. Both branches run in parallel with the display refiner.

\parhead{Temporal 3D Semantic Occupancy.}
Through depth-aware voxel lifting, shared image features are projected onto the forward half of the 3D voxel grid together with the signed offset between each voxel's depth and the predicted surface depth, distinguishing observed free space from occluded space behind a surface. Denoting the lifted BEV features at step $j$ by $F_j$ and ego-motion warping by $W_j$, a convolutional gated recurrent unit (BEV ConvGRU) aggregates temporal evidence online:\looseness-1
\begin{equation}
B_j = \operatorname{ConvGRU}\!\left(F_j,\, W_j(B_{j-1})\right).
\label{eq:occ_recurrence}
\end{equation}
A factorized 3D decoder fuses $B_j$ with local voxel features and adds a geometric free-space prior to stabilize empty-space logits. For static classes, current logits are exponentially blended with ego-motion-aligned previous logits to suppress flicker, predicting free space or one of 16 semantic classes~\cite{wei2023surroundocc} inside the front camera frustum.

\parhead{Front-View Polar LiDAR.}
In parallel, the LiDAR branch projects visual features and metric depth into $1^\circ$ front-view polar depth bins spanning $44\times 180$ elevation--azimuth cells, yielding initial hit logits $b$ and ranges $r$. Previously predicted static returns are transformed into the current LiDAR frame and rasterized on the same grid to provide temporal visibility and range cues. A history-aware polar U-Net predicts residual corrections $(u, v)$ added to these priors; eligible bins with $b + u \ge 0$ are back-projected at the bounded range $\operatorname{clip}_{[1,50]}(r + 8\tanh v)$ in meters. Architectural dimensions and training details are given in Supplementary Section~\ref{s:joint_spatial}.

% ==========================================================================
\section{Experiments}
\label{sec:exp}
% ==========================================================================

\subsection{Experimental Setup and Protocols}
\label{sec:setup}

\noindent\textbf{Datasets and Splits.}
We train and evaluate \system{} on nuScenes~\cite{caesar2020nuscenes} (700 training / 150 validation scenes) with dense 3D semantic occupancy labels from SurroundOcc~\cite{wei2023surroundocc}, and qualitatively evaluate zero-shot cross-dataset and cross-rig generalization without fine-tuning on the nuPlan~\cite{caesar2021nuplan} validation split. Unless otherwise specified, \system{} operates on the front camera at $448\times 800$ resolution with four denoising steps per latent block (NFE\,=\,4, with a two-step variant also evaluated for generation quality and throughput); for direct comparison against prior driving world models evaluated under the standard protocol~\cite{gao2024magicdrivedit,guo2025dist4d,li2025omninwm}, we additionally report 17-frame generation metrics at $224\times 400$ across all 150 nuScenes validation scenes.

\parhead{Evaluation Metrics.}
We evaluate five complementary axes:
\begin{enumerate}[leftmargin=1.4em,itemsep=1pt,topsep=2pt]
\item \emph{Visual Fidelity:} FID~\cite{heusel2017gans}, I3D FVD~\cite{unterthiner2018fvd}, paired RGB MAE (0--255), PSNR (dB), SSIM, and AlexNet LPIPS~\cite{zhang2018lpips}.
\item \emph{Trajectory Control Accuracy:} Following~\cite{he2024cameractrl,jin2025posepilot,li2025omninwm}, camera trajectories are recovered from generated videos via COLMAP~\cite{schonberger2016structure} and aligned to ground truth via $\mathrm{Sim}(3)$ to compute rotation error (RotErr, rad) and translation error (TransErr, m).
\item \emph{Multimodal Geometric and Semantic Alignment:} Metric depth AbsRel, RMSE (m), $\delta < 1.25$, and $\delta < 1.25^2$ against projected LiDAR sweeps (1--80\,m); 2D semantic mIoU (\%) against aligned pixel labels.
\item \emph{4D Novel-View Refinement and 3D Outputs:} Hole MAE, Visible MAE, PSNR, LPIPS, and static temporal warp error for refinement. Within the front camera frustum, we measure binary scene completion (SC) IoU and semantic scene completion (SSC) mIoU over 16 occupied classes. For in-image LiDAR bins, we measure angular IoU and range recall within 1\,m over both 1--50\,m and near-range 1--10\,m intervals.
\item \emph{Interactive Efficiency:} We report denoising NFE, generation throughput in frames per second (FPS), and uncached novel-view queries and sensor outputs per second.
\end{enumerate}

\parhead{Implementation Details.}
We report eight-H100 generation throughput (Supplementary Section~\ref{s:extended_results}) and fix the four-step Stage~4 generator for downstream 4D and sensor evaluations. The causal MMDiT uses width 3,072, 24 heads, 19 dual-stream and 38 single-stream blocks, $2\times 2$ latent patchification, and the pretrained 3D causal VAE~\cite{kong2024hunyuanvideo} ($4\times$ temporal stride). Streaming inference uses a nine-position rolling KV cache (one sink frame, seven recent history frames, and the current block) with 2--4 NFE per latent block (4 by default). Stage~4 FD calibration uses frozen ImageNet-pretrained ConvNeXt-tiny with a 4,096-entry FIFO queue and norm cap $\tau=0.25$. For 4D reconstruction, valid depths lie in $(1, 80)$\,m with a four-keyframe fine appearance bank; the 1.11\,M-parameter single-pass refiner is trained with AdamW across 18 degradation recipes at $448\times 800$. The joint front-view sensor head contains 26.96\,M parameters and is trained in two stages (pretraining on recorded frames followed by mixed adaptation on generated frames) with supervision from a larger sensor teacher. Complete architectural dimensions, thresholds, and schedules are provided in Supplementary Sections~\ref{s:training}--\ref{s:sensors}.

\begin{figure*}[!t]
\centering
\includegraphics[width=0.94\textwidth]{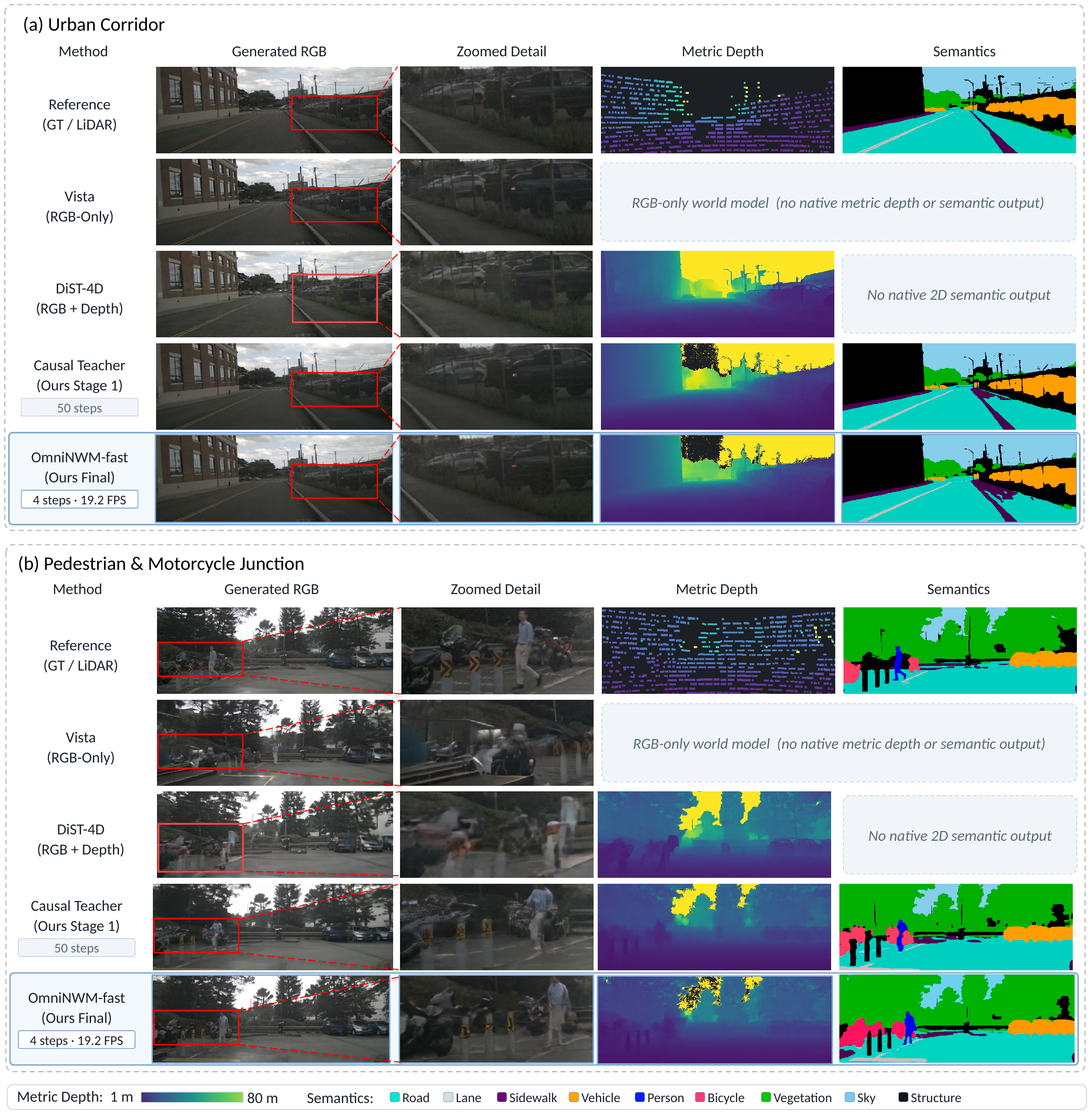}
\caption{\textbf{Qualitative multimodal forecasts on nuScenes ($t=1.35$\,s).} On (a) an urban corridor and (b) a pedestrian--motorcycle junction, four-step \system{} matches the 50-step causal teacher across RGB, detail crops, metric depth (1--80\,m), and nine-class semantics while outperforming Vista and multi-view DiST-4D.\looseness-1}
\label{fig:multimodal_comparison}
\end{figure*}

\subsection{Benchmark Results}
\label{sec:sota_gen}

\subsubsection{Video Generation Quality}
We evaluate 17-frame generation across 1,987 non-overlapping windows spanning all 150 nuScenes validation scenes, where each model receives the initial front-camera frame and the recorded ego trajectory. Two-step OmniDreams~\cite{basant2026omnidreams} additionally conditions on projected HD maps, with its 30\,Hz frames matched to the nearest target frames. FID and FVD include the reference frame, whereas paired image metrics cover the 31,792 future frames. Table~\ref{tab:sota_video} summarizes short-window visual quality and H100 generation throughput (combining published H100 timings~\cite{mittal2026orbis2} and eight-H100 rates: single-GPU for the first 16 prior baselines from BEVControl through DriveDreamer-2, eight-GPU for MagicDrive-V2, six-view OmniNWM, and the bottom block, with our four- and two-step entries measured under eight-H100 RGB streaming at $448\times 800$, Supplementary Section~\ref{s:extended_results}).

At the standard $224\times 400$ benchmark resolution, four-step \system{} achieves 4.61 FID and 42.20 FVD, closely matching the 50-step causal teacher (4.38 FID and 41.85 FVD) at $12.5\times$ fewer denoising steps. Both the four-step and two-step variants attain lower FID than all prior published driving world models and outperform HD-map-conditioned OmniDreams (6.95 FID and 64.66 FVD) as well as all prior single-view baselines in both FID and FVD (4.96 FID and 53.78 FVD at two steps). At $448\times 800$, four-step \system{} maintains a consistent margin over OmniDreams in FID (4.73 vs.\ 6.92), FVD (41.53 vs.\ 65.62), PSNR (21.73 vs.\ 19.26\,dB), SSIM (0.679 vs.\ 0.628), and LPIPS (0.207 vs.\ 0.282). Figure~\ref{fig:multimodal_comparison} compares qualitative forecasts at the 16th future frame against RGB-only Vista, multi-view DiST-4D (conditioned on six cameras, HD maps, and 3D boxes), and the 50-step causal teacher, with dilated LiDAR projections shown as reference depth.\looseness-1

\begin{table}[!tbp]
\centering
\caption{Short-window RGB generation on nuScenes (17 frames, $224\times 400$). Vol.\ Free indicates no volumetric input; H100 FPS follows the timing protocol in Section~\ref{sec:sota_gen} and Supplementary Section~\ref{s:extended_results}.\looseness-1}
\label{tab:sota_video}
\footnotesize\setlength{\tabcolsep}{2.1pt}
\begin{tabular}{lccccc}
\toprule
Method & Vol.\ Free & NFE & FID $\downarrow$ & FVD $\downarrow$ & H100 FPS $\uparrow$ \\
\midrule
BEVControl~\cite{yang2023bevcontrol} & \cmark & 50 & 24.85 & -- & 0.11 \\
BEVGen~\cite{swerdlow2024bevcontrol} & \cmark & AR & 25.54 & -- & 0.03 \\
DriveDreamer~\cite{wang2024drivedreamer} & \cmark & 50 & 14.90 & 340.80 & 0.66 \\
Vista~\cite{gao2025vista} & \cmark & 50 & 6.90 & 89.40 & 0.58 \\
DrivingWorld~\cite{hu2024drivingworld} & \cmark & AR & 7.40 & 90.90 & 0.08 \\
Epona~\cite{zhang2025epona} & \cmark & 50 & 7.50 & 82.80 & 0.40 \\
\midrule
WoVoGen~\cite{lu2023wovogen} & \xmark & 50 & 27.60 & 417.70 & 0.11 \\
X-Scene~\cite{yang2025xscene} & \xmark & 50 & 11.29 & -- & 0.39 \\
OccScene~\cite{li2025occscene} & \xmark & 50 & 11.87 & -- & 0.33 \\
UniScene~\cite{li2025uniscene} & \xmark & 50 & 6.45 & 71.94 & 0.08 \\
DiST-4D~\cite{guo2025dist4d} & \xmark & 50 & 7.40 & 25.55 & 0.07 \\
\midrule
MagicDrive~\cite{gao2024magicdrive} & \cmark & 50 & 16.20 & -- & 0.11 \\
Panacea~\cite{wen2024panacea} & \cmark & 50 & 16.96 & 139.00 & 0.16 \\
Drive-WM~\cite{wang2024drivewm} & \cmark & 50 & 15.80 & 122.70 & 0.08 \\
GenAD~\cite{yang2024predictive} & \cmark & 50 & 15.40 & 184.00 & 0.18 \\
DriveDreamer-2~\cite{zhao2024drivedreamer2} & \cmark & 50 & 11.20 & 55.70 & 0.33 \\
MagicDrive-V2~\cite{gao2024magicdrivedit} & \cmark & 50 & 20.91 & 94.84 & 0.61 \\
OmniNWM (6-View)~\cite{li2025omninwm} & \cmark & 50 & 5.45 & \textbf{23.63} & 0.33 \\
\midrule
OmniNWM (1-View, Causal) & \cmark & 50 & \textbf{4.38} & 41.85 & 1.40 \\
OmniDreams~\cite{basant2026omnidreams} (+Map) & \cmark & 2 & 6.95 & 64.66 & 13.50 \\
\rowcolor{rowhl}
\textbf{\system{}} & \textbf{\cmark} & \textbf{4} & 4.61 & 42.20 & 19.2 \\
\rowcolor{rowhl}
\textbf{\system{}} & \textbf{\cmark} & \textbf{2} & 4.96 & 53.78 & \textbf{31.5} \\
\bottomrule
\end{tabular}
\end{table}

\subsubsection{Trajectory Control Accuracy}
We recover camera trajectories from the first 17 frames of each scene using COLMAP~\cite{schonberger2016structure} and align reconstructed trajectories to the recorded poses with $\mathrm{Sim}(3)$. As reported in Table~\ref{tab:control_acc}, map-free four-step \system{} achieves a rotation error of 0.71\,rad and a translation error of 1.75\,m, reducing rotation error by 58.0\% relative to HD-map-conditioned OmniDreams (1.69\,rad) while also lowering translation error (1.82\,m). Compared with the 50-step single-view causal teacher (0.65\,rad and 1.71\,m), four-step distillation preserves trajectory adherence at $12.5\times$ fewer denoising steps, substantially outperforming prior published camera-control baselines (including the fine-tuned MotionCtrl and CameraCtrl variants from~\cite{li2025omninwm}, while six-view 50-step OmniNWM benefits from panoramic multi-camera overlap during triangulation).\looseness-1

\begin{table}[!t]
\centering
\caption{Trajectory control accuracy on nuScenes (COLMAP $\mathrm{Sim}(3)$ alignment). Upper block: published baselines~\cite{li2025omninwm}; lower block: single-view generators. Norm: canonical Pl\"ucker normalization.\looseness-1}
\label{tab:control_acc}
\footnotesize\setlength{\tabcolsep}{6.7pt}
\begin{tabular}{lcccc}
\toprule
Method & Norm & NFE & RotErr $\downarrow$ & TransErr $\downarrow$ \\
 & &  & (rad) & (m) \\
\midrule
MotionCtrl~\cite{wang2024motionctrl} & -- & 50 & 2.36 & 12.71 \\
CameraCtrl~\cite{he2024cameractrl} & -- & 50 & 1.67 & 9.48 \\
PosePilot~\cite{jin2025posepilot} + Vista~\cite{gao2025vista} & -- & 50 & 1.53 & 6.52 \\
UniScene~\cite{li2025uniscene} & -- & 50 & 1.62 & 7.56 \\
OmniNWM (6-View)~\cite{li2025omninwm} & \cmark & 50 & \textbf{0.16} & \textbf{1.18} \\
\midrule
OmniDreams~\cite{basant2026omnidreams} (+Map) & -- & 2 & 1.69 & 1.82 \\
Causal Teacher & \cmark & 50 & 0.65 & 1.71 \\
\rowcolor{rowhl}
\textbf{\system{}} & \cmark & 4 & 0.71 & 1.75 \\
\bottomrule
\end{tabular}
\end{table}

\begin{figure*}[!t]
\centering
\includegraphics[width=0.90\textwidth]{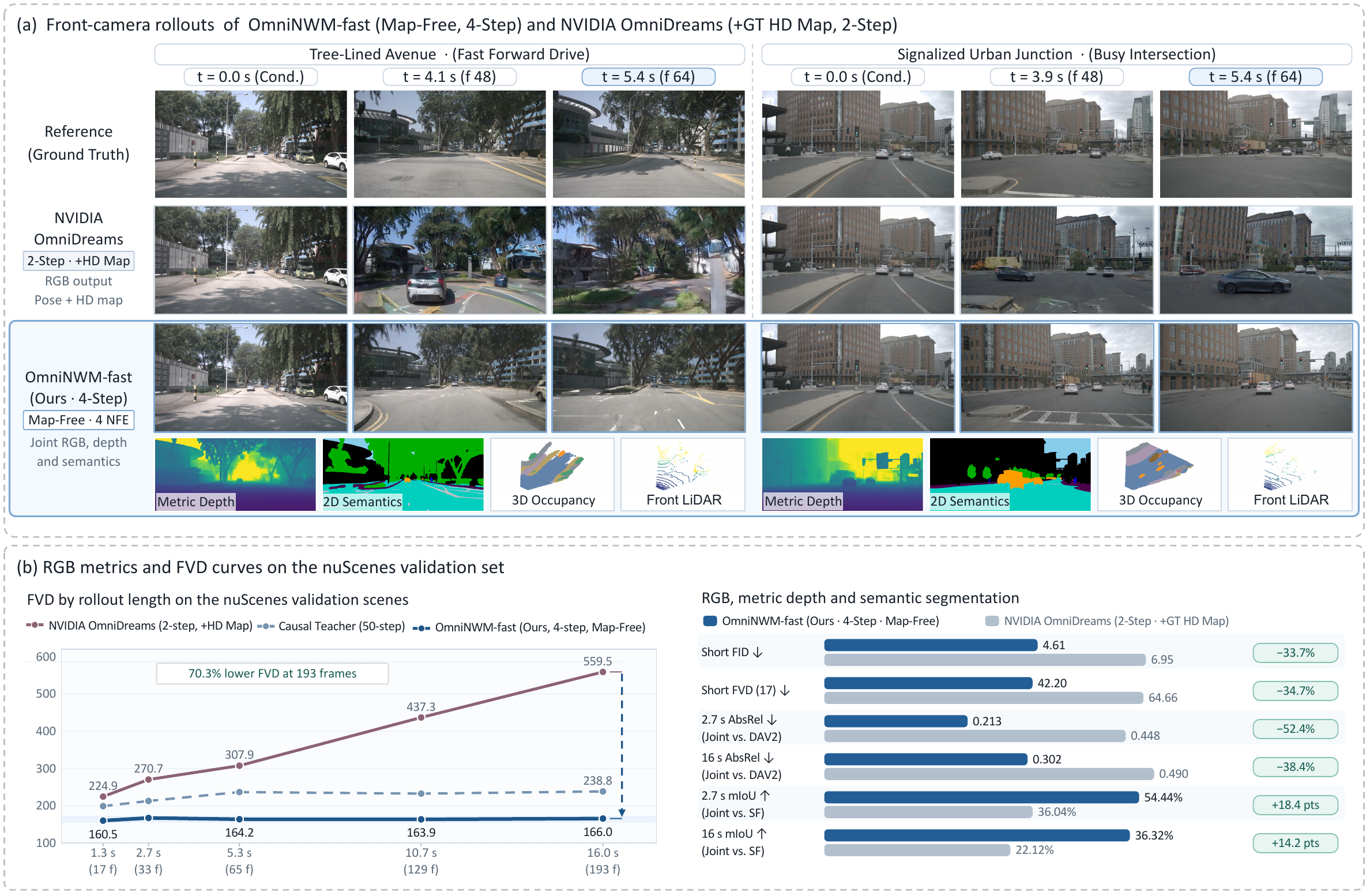}
\caption{\textbf{Long-horizon front-camera rollouts on nuScenes.} (a) Continuous forecasts along a tree-lined avenue and an urban junction, alongside frame-64 ($t=5.4$\,s) depth, semantics, and 3D sensor outputs. (b) Prefix FVD curves over 150 uninterrupted rollouts and summary bars from Tables~\ref{tab:sota_video} and~\ref{tab:multimodal_align}, illustrating flat long-horizon error versus OmniDreams.}
\label{fig:temporal_comparison}
\end{figure*}

\subsubsection{Metric Depth and Semantic Alignment}
Table~\ref{tab:multimodal_align} compares joint prediction with monocular estimates from generated RGB, applying the same Depth Anything V2 Metric Outdoor Small (DAV2)~\cite{yang2024dav2} and SegFormer-B0 (SF)~\cite{xie2021segformer} weights to both generators. We score 33-frame (2.7\,s) and 193-frame (16\,s) horizons across all 150 validation scenes (using prefixes of uninterrupted rollouts for OmniDreams and matched-length runs for OmniNWM variants), excluding the conditioning frame and pooling depth errors over valid projected LiDAR pixels (1--80\,m).\looseness-1

At 2.7\,s, \system{} reduces AbsRel from 0.448 for OmniDreams with DAV2 to 0.213 and RMSE from 10.36 to 7.56\,m while raising $\delta_1$ to 0.750 and $\delta_2$ to 0.914. Its nine-class mIoU rises from 36.04\% to 54.44\% (+18.40 percentage points), closely matching the 50-step causal teacher (54.90\%).

At 16\,s, we separate the effect of the RGB generator from that of joint prediction. Switching the RGB input from OmniDreams to \system{} lowers DAV2 AbsRel from 0.490 to 0.465 and raises SF mIoU from 22.12\% to 29.69\%. On the same \system{} rollouts, joint prediction further lowers AbsRel to 0.302 and raises mIoU to 36.32\%, a gain of 14.20 percentage points over OmniDreams with SF. Depth RMSE follows the same ordering (13.35, 11.42, and 10.08\,m).

\begin{table}[!tbp]
\centering
\caption{Metric depth (1--80\,m) and nine-class semantic alignment over 150 nuScenes validation scenes. DAV2/SF denotes monocular prediction from generated RGB.}
\label{tab:multimodal_align}
\footnotesize\setlength{\tabcolsep}{2.8pt}
\begin{tabular}{lccccc}
\toprule
Method & AbsRel $\downarrow$ & RMSE $\downarrow$ & $\delta_1$ $\uparrow$ & $\delta_2$ $\uparrow$ & mIoU $\uparrow$ \\
\midrule
\multicolumn{6}{l}{\emph{2.7\,s \quad 4,800 future frames, 750 scans}} \\
OmniDreams~\cite{basant2026omnidreams}+DAV2/SF & 0.448 & 10.36 & 0.213 & 0.778 & 36.04 \\
\system{}+DAV2/SF & 0.415 & 9.94 & 0.234 & 0.811 & 39.20 \\
Released OmniNWM (50) & 0.242 & 8.09 & 0.678 & 0.904 & 51.64 \\
Causal Teacher (50) & 0.217 & 8.55 & 0.749 & 0.912 & \textbf{54.90} \\
\rowcolor{rowhl}
\textbf{\system{} (4)} & \textbf{0.213} & \textbf{7.56} & \textbf{0.750} & \textbf{0.914} & 54.44 \\
\midrule
\multicolumn{6}{l}{\emph{16\,s \quad 28,800 future frames, 4,800 scans}} \\
OmniDreams~\cite{basant2026omnidreams}+DAV2/SF & 0.490 & 13.35 & 0.216 & 0.615 & 22.12 \\
\system{}+DAV2/SF & 0.465 & 11.42 & 0.240 & 0.757 & 29.69 \\
Released OmniNWM (50) & 0.537 & 15.88 & 0.568 & 0.787 & 24.30 \\
Causal Teacher (50) & 0.323 & 10.62 & 0.622 & 0.822 & 35.69 \\
\rowcolor{rowhl}
\textbf{\system{} (4)} & \textbf{0.302} & \textbf{10.08} & \textbf{0.642} & \textbf{0.837} & \textbf{36.32} \\
\bottomrule
\end{tabular}
\end{table}

\begin{table*}[!t]
\centering
\caption{Continuous 16\,s (193-frame) front-camera rollouts across 150 nuScenes validation scenes. OmniDreams uses projected HD maps and DAV2/SF for depth and semantics.}
\label{tab:long_horizon}
\footnotesize\setlength{\tabcolsep}{10.0pt}
\begin{tabular}{lccccccc}
\toprule
Method & NFE & FVD$_{65}$ $\downarrow$ & FVD$_{129}$ $\downarrow$ & FVD$_{193}$ $\downarrow$ & MAE$_{16\text{s}}$ $\downarrow$ & mIoU$_{16\text{s}}$ $\uparrow$ & AbsRel$_{16\text{s}}$ $\downarrow$ \\
\midrule
OmniDreams~\cite{basant2026omnidreams} (+HD Map) & 2 & 307.89 & 437.27 & 559.50 & 36.32 & 22.12 & 0.490 \\
Causal Teacher (1-View) & 50 & 237.04 & 232.86 & 238.83 & 26.82 & 35.69 & 0.323 \\
\rowcolor{rowhl}
\textbf{\system{}} & \textbf{4} & \textbf{164.15} & \textbf{163.86} & \textbf{165.96} & \textbf{22.34} & \textbf{36.32} & \textbf{0.302} \\
\bottomrule
\end{tabular}
\end{table*}

\begin{figure*}[!t]
\centering
\includegraphics[width=0.88\textwidth]{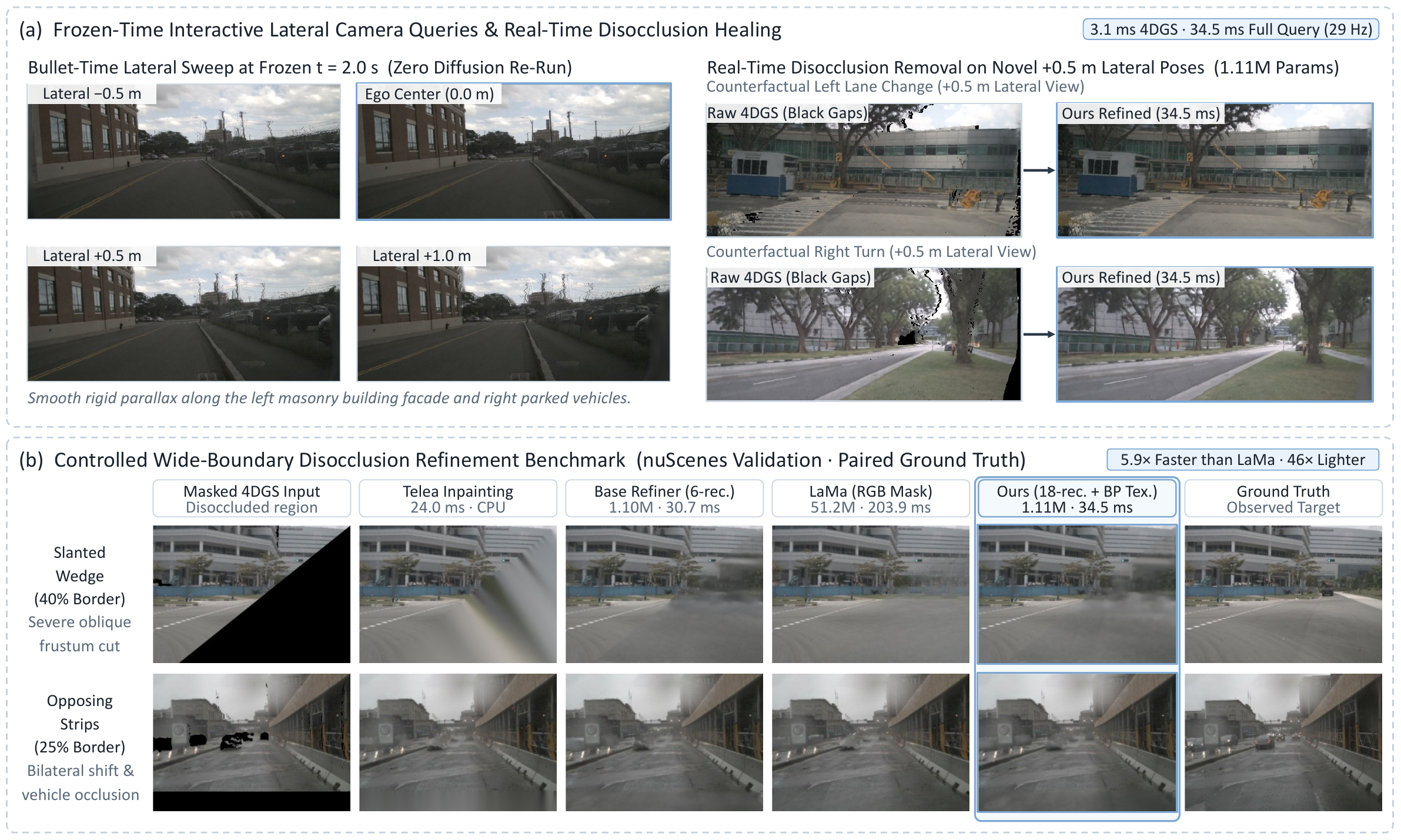}
\caption{\textbf{Frozen-time 4D camera sweeps and wide-boundary refinement.} (a) Bullet-time lateral sweeps ($-0.5$ to $+1.0$\,m at $t=2.0$\,s) without re-running diffusion and real-time disocclusion removal (34.5\,ms) during counterfactual maneuvers. (b) Controlled wide-boundary completion (40\% wedge, 25\% opposing strips), where our 1.11\,M refiner surpasses 51.2\,M LaMa at $5.9\times$ higher speed.}
\label{fig:bullet}
\end{figure*}

\subsubsection{Long-Horizon Rollout Stability}
\label{sec:long_horizon}

We generate one continuous 193-frame sequence from the start of each validation scene with no further RGB observations; each FVD column in Table~\ref{tab:long_horizon} scores a prefix (including the reference frame), while the final three columns pool all 28,800 future frames (or matched LiDAR scans) across the 150 sequences.

Across prefixes from 17 to 129 frames in Fig.~\ref{fig:temporal_comparison}(b), FVD stays nearly flat for \system{} (160.48 to 163.86) while rising sharply for OmniDreams (224.92 to 437.27). In Table~\ref{tab:long_horizon}, \system{} remains stable across 65, 129, and 193 frames (164.15, 163.86, and 165.96), finishing 70.3\% below OmniDreams (559.50) and 30.5\% below the 50-step causal teacher (238.83). Over the full 16\,s rollout, four-step \system{} improves RGB, depth, and semantic accuracy over the 50-step causal teacher (22.34 vs.\ 26.82 RGB MAE, 0.302 vs.\ 0.323 depth AbsRel, and 36.32\% vs.\ 35.69\% mIoU).

\begin{table*}[!t]
\centering
\caption{Novel-view disocclusion completion and wide-boundary refinement across four held-out logs (18 recipes, $448\times 800$). Query p50 is single-H100 median uncached latency.}
\label{tab:refiner_eval}
\footnotesize\setlength{\tabcolsep}{4.6pt}
\begin{tabular}{lcccccccccc}
\toprule
\multirow{2}{*}{Method} & \multirow{2}{*}{Params} & \multicolumn{2}{c}{Side Strip (60\%)} & \multicolumn{2}{c}{Wedge (40\%)} & \multicolumn{2}{c}{Opposing (25\%)} & \multicolumn{2}{c}{All 18 Recipes} & Query \\
\cmidrule(lr){3-4}\cmidrule(lr){5-6}\cmidrule(lr){7-8}\cmidrule(lr){9-10}\cmidrule(l){11-11}
 & (M) & MAE $\downarrow$ & LPIPS $\downarrow$ & MAE $\downarrow$ & LPIPS $\downarrow$ & MAE $\downarrow$ & LPIPS $\downarrow$ & Mean MAE $\downarrow$ & Warp Err $\downarrow$ & p50 (ms) \\
\midrule
Raw 4DGS Raster & -- & 86.24 & 0.6602 & 81.94 & 0.5092 & 80.20 & 0.4093 & 80.42 & 8.86 & \textbf{13.17} \\
Telea~\cite{telea2004image} & -- & 47.76 & 0.5618 & 36.15 & 0.4232 & 18.76 & 0.2878 & 25.43 & 8.19 & 23.97 \\
LaMa (Pretrained)~\cite{suvorov2022lama} & 51.20 & 33.95 & \textbf{0.4281} & 22.78 & 0.3006 & 14.57 & 0.2130 & 18.66 & 7.88 & 203.90 \\
\rowcolor{rowhl}
\textbf{Ours (Boundary-Exp.\ + BP Tex.)} & \textbf{1.11} & \textbf{29.17} & 0.4640 & \textbf{22.38} & \textbf{0.2976} & \textbf{14.52} & \textbf{0.2055} & \textbf{17.80} & \textbf{7.76} & 34.48 \\
\bottomrule
\end{tabular}
\end{table*}

\begin{figure*}[!t]
\centering
\includegraphics[width=0.93\textwidth]{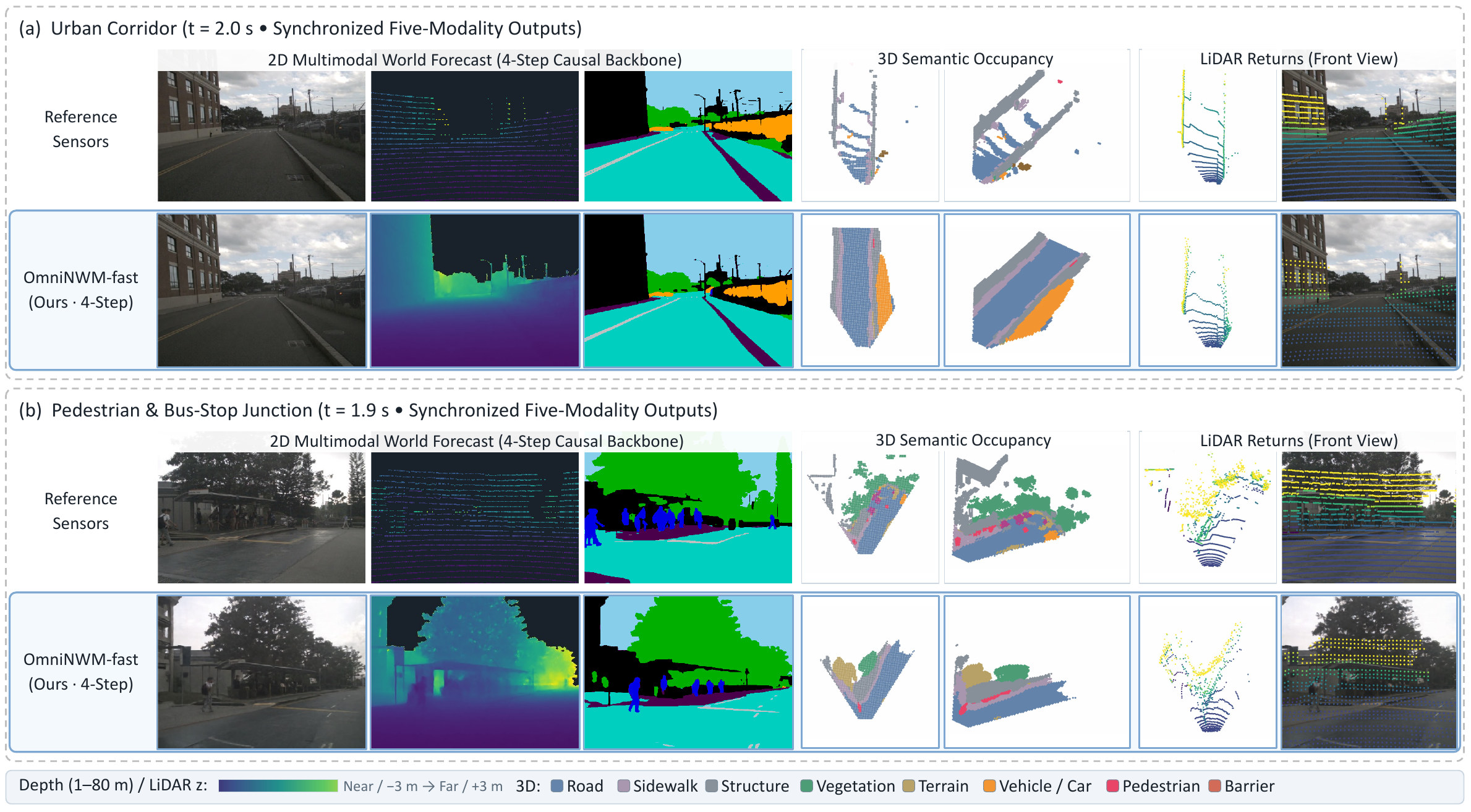}
\caption{\textbf{Five synchronized outputs from a single front-camera rollout.} On (a) an urban corridor ($t=2.0$\,s) and (b) a bus-stop junction ($t=1.9$\,s), \system{} jointly produces RGB, metric depth, 2D semantics, front-view 3D occupancy, and LiDAR returns matching time-aligned reference observations.}
\label{fig:spatial_readouts}
\end{figure*}

\begin{figure*}[!t]
\centering
\includegraphics[width=0.90\textwidth]{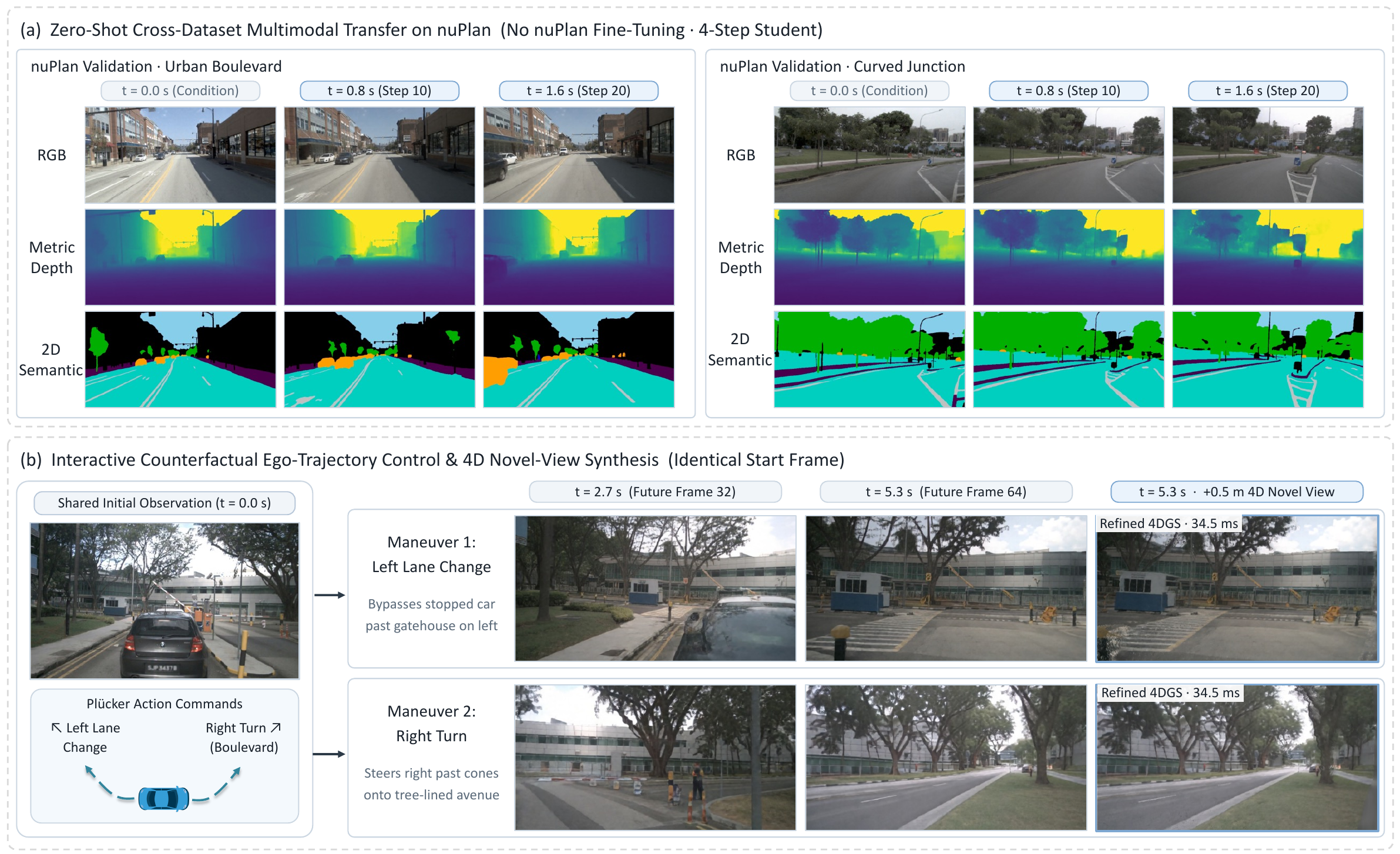}
\caption{\textbf{Zero-shot cross-rig transfer and counterfactual control.} (a) Without fine-tuning, four-step \system{} transfers directly from nuScenes to unseen nuPlan camera rigs with aligned RGB, depth, and semantics. (b) From an identical start frame, distinct Pl\"ucker commands steer divergent 5.3\,s futures queryable from refined $+0.5$\,m viewpoints.}
\label{fig:zeroshot_control}
\end{figure*}

\begin{table*}[!t]
\centering
\caption{Ablation studies on (a) four-stage causal distillation and FD calibration (150 nuScenes scenes, 16\,s) and (b) streaming 4DGS layering and causal RGB refinement (mean of 18 held-out recipes).}
\label{tab:ablation_all}
\footnotesize\setlength{\tabcolsep}{2.5pt}
\begin{tabular}{lcccccc}
\toprule
\multicolumn{7}{@{}l}{\textbf{(a) Few-Step Causal Distillation \& Geometry-Protected FD Calibration (nuScenes Val, 150 Scenes, 16\,s)}} \\
\midrule
Configuration & NFE & FVD$_{193}$ $\downarrow$ & RGB MAE $\downarrow$ & Sharpness $\uparrow$ & Depth AbsRel $\downarrow$ & Sem.\ mIoU (\%) $\uparrow$ \\
\midrule
Stage 1: Causal AR Diffusion (Teacher Forcing) & 50 & 238.83 & 26.82 & 0.867 & 0.323 & 35.69 \\
+ Stage 2: Flow-Map / Consistency Init & 4 & 427.36 & 29.02 & 0.992 & 0.391 & 34.59 \\
+ Stage 3: Asymmetric DMD (Self-Forcing) & 4 & 179.23 & 24.34 & 0.807 & 0.305 & 36.10 \\
\rowcolor{rowhl}
\textbf{+ Stage 4: ConvNeXt-tiny FD + Asym.\ Proj.\ (Ours)} & \textbf{4} & \textbf{165.96} & \textbf{22.34} & 0.819 & \textbf{0.302} & \textbf{36.32} \\
\midrule
\multicolumn{7}{@{}l}{\textbf{(b) Streaming 4D Reconstruction \& Causal RGB Refinement Components (Held-Out Logs, Mean of 18 Recipes)}} \\
\midrule
Configuration & Params (M) & Hole MAE $\downarrow$ & Visible MAE $\downarrow$ & PSNR (dB) $\uparrow$ & LPIPS $\downarrow$ & Temp.\ Warp Err $\downarrow$ \\
\midrule
Persistent Static Geometry Only (No Recent Fine Layer) & -- & 71.55 & 39.57 & 11.65 & 0.7752 & 9.13 \\
Full 4DGS + Refiner (w/o Causal History Copy Gate) & 1.10 & 19.90 & 6.71 & 23.81 & 0.2973 & 7.78 \\
Full 4DGS + Refiner (w/o Dynamic Veto $v_d$) & 1.10 & 20.00 & 6.71 & 23.76 & 0.2723 & 7.88 \\
Full 4DGS + Refiner (6 Base Recipes Only) & 1.10 & 24.99 & 6.71 & 22.53 & 0.2818 & 8.20 \\
Full 4DGS + Refiner (w/o Temporal Residual $\mathcal{L}_{\mathrm{temp}}$) & 1.10 & 19.81 & 6.71 & 23.81 & 0.2723 & 7.89 \\
\rowcolor{rowhl}
\textbf{Full 4DGS + Boundary-Expanded Refiner (Ours)} & \textbf{1.10} & \textbf{19.17} & \textbf{6.68} & \textbf{23.96} & \textbf{0.2710} & \textbf{7.72} \\
\bottomrule
\end{tabular}
\end{table*}

\begin{table}[!t]
\centering
\caption{Front-view 3D occupancy and LiDAR evaluation on 150 nuScenes validation scenes (\%, 1\,m LiDAR tolerance). The first four rows of (b) share the frozen baseline LiDAR head.}
\label{tab:spatial_endpoint}
\footnotesize
\textit{(a) Occupancy on the same four-step rollouts}\par
\setlength{\tabcolsep}{7.2pt}
\begin{tabular}{lrrrr}
\toprule
& \multicolumn{2}{c}{2.7\,s} & \multicolumn{2}{c}{16\,s} \\
\cmidrule(lr){2-3}\cmidrule(lr){4-5}
Head & SC IoU $\uparrow$ & SSC mIoU $\uparrow$ & SC IoU $\uparrow$ & SSC mIoU $\uparrow$ \\
\midrule
Adapters & 24.62 & 4.62 & 17.49 & 2.35 \\
\rowcolor{rowhl}
\textbf{Ours} & \textbf{29.60} & \textbf{9.44} & \textbf{20.97} & \textbf{3.69} \\
\bottomrule
\end{tabular}\par\medskip
\textit{(b) Front LiDAR at 16\,s}\par
\setlength{\tabcolsep}{1.7pt}
\begin{tabular}{lrrr}
\toprule
Model & Ang.\ IoU $\uparrow$ & Recall 1--50\,m $\uparrow$ & Recall 1--10\,m $\uparrow$ \\
\midrule
OmniDreams + DAV2/SF & 55.75 & 21.92 & 42.45 \\
OmniNWM (50 steps) & 59.38 & \textbf{45.49} & \textbf{81.80} \\
Causal Teacher (50 steps) & 59.95 & 37.05 & 67.59 \\
\system{} (Frozen) & 60.51 & 41.51 & 75.88 \\
\system{} (Adapters) & 62.93 & 41.53 & 71.84 \\
\rowcolor{rowhl}
\textbf{\system{} (Ours)} & \textbf{69.50} & 43.86 & 78.12 \\
\bottomrule
\end{tabular}
\end{table}

\begin{table}[!t]
\centering
\caption{System throughput at $448\times 800$. Generation rows report eight-H100 rates; asynchronous 4D rendering, refinement, and joint sensor prediction run on a single GPU.}
\label{tab:efficiency}
\footnotesize\setlength{\tabcolsep}{6pt}
\begin{tabularx}{\columnwidth}{Xr}
\toprule
Pipeline Stage / Operation & FPS / Hz \\
\midrule
OmniNWM (50 steps) & 1.24\,FPS \\
Causal Teacher (50 steps) & 1.40\,FPS \\
OmniDreams (2 steps)~\cite{basant2026omnidreams} & 13.50\,FPS \\
\rowcolor{rowhl}
\textbf{\system{} (4 steps, RGB streaming)} & \textbf{19.2\,FPS} \\
\rowcolor{rowhl}
\textbf{\system{} (2 steps, RGB streaming)} & \textbf{31.5\,FPS} \\
Streaming VAE decoding (RGB, depth, semantics) & 23.60\,FPS \\
\midrule
\multicolumn{2}{l}{\textit{Asynchronous 4D queries \& sensor outputs}} \\
4D Gaussian rasterization & 321.08\,Hz \\
\rowcolor{rowhl}
\textbf{Uncached novel-view query with refinement} & \textbf{29.00\,Hz} \\
Joint front-view occupancy and LiDAR & 90.58\,Hz \\
\bottomrule
\end{tabularx}
\end{table}

\subsubsection{4D Reconstruction and View Refinement}
\label{sec:bullet_eval}

We evaluate the streaming 4D Gaussian mapper and causal history-guided RGB refiner across four held-out validation logs (1,512 degraded frames across 18 recipes with equal log weighting and 1,008 static temporal pairs; Hole MAE and warp error on 0--255, full-frame LPIPS at $448\times 800$, and single-H100 median uncached query latency) and on frozen-timestamp lateral virtual-camera sweeps ($\pm 0.5$\,m to $\pm 1.0$\,m) driven by our four-step generator.

Table~\ref{tab:refiner_eval} compares our 1.11\,M-parameter causal refiner against raw rasterization, Telea~\cite{telea2004image}, and the 51.2\,M-parameter pretrained LaMa inpainter~\cite{suvorov2022lama}. Across all 18 degradation recipes, our refiner reduces mean hole MAE from 80.42 (raw raster) and 25.43 (Telea) to 17.80, surpassing LaMa (18.66) while achieving the lowest static temporal warp error (7.76 vs.\ 7.88). It outperforms LaMa on 60\% side-strip MAE (29.17 vs.\ 33.95), 40\% slanted-wedge MAE and LPIPS (22.38 / 0.2976 vs.\ 22.78 / 0.3006), and 25\% opposing-strip MAE and LPIPS (14.52 / 0.2055 vs.\ 14.57 / 0.2130), while running $5.9\times$ faster (34.48 vs.\ 203.90\,ms uncached query p50) with $46\times$ fewer parameters. Figure~\ref{fig:bullet} illustrates frozen-time lateral camera sweeps and wide-boundary completion.

\subsubsection{Front-View Occupancy and LiDAR}
\label{sec:spatial_eval}

Figure~\ref{fig:spatial_readouts} visualizes the five synchronized outputs produced from a single front-camera rollout with our joint front-view sensor head. Table~\ref{tab:spatial_endpoint}(a) quantitatively compares our joint front-view head against separate residual adapters (Adapters) on identical four-step forecasts across all 150 nuScenes validation scenes. At 2.7\,s, the joint head raises frustum SC IoU from 24.62\% to 29.60\% (+4.98 percentage points) and more than doubles SSC mIoU from 4.62\% to 9.44\%. At 16\,s, it reaches 20.97\% SC IoU and 3.69\% SSC mIoU, outperforming the adapters (17.49\% and 2.35\%) and achieving $1.78\times$ the 11.8\% SC IoU of OmniDreams paired with DAV2/SF and the frozen baseline occupancy head (Supplementary Section~\ref{s:front_eval}).

For 16\,s front-view LiDAR (Table~\ref{tab:spatial_endpoint}(b), where cross-generator baselines share the frozen baseline LiDAR head), our joint head attains the highest angular IoU (69.50\%), improving by 6.57 percentage points over the adapters (62.93\%) and by 13.75 points over OmniDreams with DAV2/SF (55.75\%). Its range recall reaches 43.86\% at 1--50\,m and 78.12\% at 1--10\,m, doubling the 1--50\,m recall of OmniDreams (21.92\%) and surpassing both the adapters (41.53\%) and the 50-step causal teacher (37.05\%). Relative to the 50-step OmniNWM baseline, our four-step model improves angular IoU by 10.12 points with slightly lower range recall (43.86\% vs.\ 45.49\%) while generating over $15\times$ faster. Extended evaluations, per-class occupancy breakdowns, and protocol details appear in Supplementary Sections~\ref{s:joint_spatial} and~\ref{s:front_eval}.

\subsubsection{Zero-Shot Transfer and Control}
\label{sec:zeroshot}

Because \system{} retains OmniNWM's canonical Pl\"ucker ray-map conditioning, the distilled four-step generator transfers directly across unseen camera intrinsics, sensor mounts, and cities without fine-tuning. Figure~\ref{fig:zeroshot_control}(a) shows zero-shot rollouts on unseen nuPlan validation logs spanning an urban boulevard and a curved junction, producing coherent RGB, metric depth, and 2D semantics (additional multi-city nuPlan examples appear in Supplementary Fig.~\ref{fig:s_gallery_nuplan}). Figure~\ref{fig:zeroshot_control}(b) further demonstrates interactive counterfactual control: conditioned on an identical nuScenes frame at $t=0.0$\,s, diverging ego trajectories (left lane change vs.\ right turn) synthesize distinct, physically consistent futures up to $t=5.3$\,s, each immediately queryable from $+0.5$\,m lateral viewpoints refined in 34.5\,ms.

\subsubsection{System Throughput}
\label{sec:cost_eval}

Table~\ref{tab:efficiency} reports generation and downstream component throughput at $448\times 800$. For steady-state BF16 RGB streaming (four-frame blocks with the native VAE) on eight NVIDIA H100 SXM5 GPUs, \system{} achieves 19.2\,FPS at four steps and 31.5\,FPS at two steps ($1.64\times$ speedup; 15.9 and 23.5\,FPS when decoding all three modalities with the native VAE, Supplementary Section~\ref{s:extended_results}), compared with eight-H100 17-frame clip rates of 13.50\,FPS for two-step OmniDreams, 1.40\,FPS for the causal teacher, and 1.24\,FPS for released OmniNWM. Parallel streaming VAE decoding of RGB, depth, and semantics runs at 23.60\,FPS across eight streams. Once a frame enters the 4D map, a single GPU supports Gaussian rasterization at 321.08\,Hz and complete uncached novel-view queries with causal refinement at 29.00\,Hz. Joint front-view occupancy and LiDAR prediction runs at 90.58\,Hz (11.04\,ms median latency per frame on a single GPU; Supplementary Section~\ref{s:joint_spatial}), well above the 19.2--31.5\,FPS streaming generator rate and adding negligible overhead when run concurrently.

\subsection{Ablation Studies}
\label{sec:ablation}

Table~\ref{tab:ablation_all} evaluates the contributions of each stage in our distillation pipeline and each component of the streaming 4D map and refiner. Extended sensor comparisons, feature-encoder and sampling studies, and refiner evaluations appear in Supplementary Tables~\ref{tab:s_spatial_readouts} through~\ref{tab:s_query_profile}.

\parhead{Distillation and FD Calibration.}
In Table~\ref{tab:ablation_all}(a), flow-map initialization enables four-step sampling but suffers from autoregressive drift over 16\,s (427.36 FVD$_{193}$). Adding Stage~3 self-forcing asymmetric DMD reduces FVD$_{193}$ to 179.23 and RGB MAE to 24.34, though high-frequency sharpness (generated-to-recorded spatial gradient ratio, 1.0 matching ground truth) softens from 0.992 to 0.807. Stage~4 ConvNeXt-tiny FD calibration with asymmetric gradient projection improves every metric over Stage~3, lowering FVD$_{193}$ to 165.96 and RGB MAE to 22.34 while raising sharpness ($0.807 \to 0.819$), improving depth AbsRel ($0.305 \to 0.302$), and lifting semantic mIoU ($36.10\% \to 36.32\%$). Supplementary Table~\ref{tab:s_fd_pilot} further compares feature encoders for FD calibration.

\parhead{4D Refinement and Sensor Outputs.}
In Table~\ref{tab:ablation_all}(b), removing the recent fine appearance bank degrades novel-view PSNR from 23.96 to 11.65\,dB. Expanding training from 6 to 18 wide-boundary recipes lowers mean hole MAE from 24.99 to 19.17 and warp error from 8.20 to 7.72, while disabling the history copy gate raises LPIPS (0.2710 to 0.2973), removing the dynamic veto increases hole MAE to 20.00, and omitting the temporal residual loss degrades both hole MAE (19.81) and warp error (7.89). Appending the lightweight band-pass texture head (BP Tex.) further reduces mean hole MAE to 17.80 (Table~\ref{tab:refiner_eval} and Supplementary Table~\ref{tab:s_refiner_variants}). For the baseline LiDAR head, road-plane calibration raises 16\,s front recall from 31.71\% to 41.51\% (Supplementary Table~\ref{tab:s_spatial_readouts}).

% ==========================================================================
\section{Conclusion}
\label{sec:conclusion}
% ==========================================================================

We presented \system{}, a real-time interactive 4D driving world model that unifies action-controllable causal generation with online 4D scene reconstruction and front-view 3D sensor prediction. Building on OmniNWM's joint multimodal latent manifold and canonical Pl\"ucker ray-map control, \system{} compresses causal RGB--depth--semantic synthesis to a few denoising steps through consistency initialization, self-forcing asymmetric DMD, and geometry-protected feature-space calibration. Online layered 4D Gaussian mapping and a compact causal history-guided refiner enable continuous off-trajectory navigation and frozen-time inspection at interactive rates, while a lightweight joint sensor head with a shared visual encoder predicts synchronized front-view 3D semantic occupancy and LiDAR returns using aligned temporal context. Evaluations on nuScenes and zero-shot nuPlan demonstrate strong gains in visual fidelity, long-horizon stability, multimodal alignment, and interactive efficiency over prior driving world models. In future work, we plan to extend our few-step causal distillation, streaming 4D reconstruction, and joint sensor prediction to full panoramic multi-camera rigs for closed-loop autonomous driving simulation.

\begingroup
\renewcommand{\footnotesize}{\fontsize{7.45pt}{8.35pt}\selectfont}
\renewcommand{\IEEEbibitemsep}{0pt plus 0.1pt}
\microtypecontext{expansion=references}

\endgroup

\clearpage

\setcounter{section}{0}
\setcounter{figure}{0}
\setcounter{table}{0}
\setcounter{equation}{0}
\setcounter{algorithm}{0}
\renewcommand{\theHsection}{supp.\arabic{section}}
\renewcommand{\theHfigure}{supp.\arabic{figure}}
\renewcommand{\theHtable}{supp.\arabic{table}}
\renewcommand{\theHequation}{supp.\arabic{equation}}
\renewcommand{\theHalgorithm}{supp.\arabic{algorithm}}
\renewcommand{\topfraction}{0.88}
\renewcommand{\dbltopfraction}{0.88}
\renewcommand{\bottomfraction}{0.60}
\renewcommand{\textfraction}{0.08}
\renewcommand{\floatpagefraction}{0.75}
\renewcommand{\dblfloatpagefraction}{0.75}
\setlength{\textfloatsep}{7pt plus 2pt minus 2pt}
\setlength{\dbltextfloatsep}{6pt plus 2pt minus 1pt}
\setlength{\floatsep}{5pt plus 2pt minus 1pt}
\setlength{\dblfloatsep}{4pt plus 2pt minus 1pt}
\renewcommand{\parhead}[1]{\vspace{2pt}\noindent\textbf{#1}}

\renewcommand{\thetable}{S-\Roman{table}}
\renewcommand{\thefigure}{S-\arabic{figure}}
\renewcommand{\thealgorithm}{S-\arabic{algorithm}}
\renewcommand{\theequation}{S-\arabic{equation}}

\twocolumn[{\centering
\pdfbookmark[0]{Supplementary Material}{supplement}
\LARGE\bfseries Supplementary Material for OmniNWM-fast\par\vspace{16pt}}]
We give the training objectives, architecture, and evaluation protocols for \system{}, followed by additional quantitative results and examples of novel-view rendering.

% ==========================================================================
\section{Notation and Formal Problem Specification}
\label{s:notation}
% ==========================================================================

Table~\ref{tab:s_notation} summarizes the notation used throughout the main paper and this supplement.

\begin{table}[!h]
\centering
\caption{Summary of primary symbols and notation.}
\label{tab:s_notation}
\footnotesize\setlength{\tabcolsep}{4pt}
\begin{tabularx}{\columnwidth}{lX}
\toprule
Symbol & Meaning \\
\midrule
$\mathbf{I}_t, \mathbf{D}_t, \mathbf{M}_t$ & Synchronized RGB image, metric depth (m), and semantic map at scene time $t$ \\
$\mathbf{O}_t, \mathbf{L}_t$ & Predicted 3D semantic occupancy grid and simulated LiDAR returns in the LiDAR frame \\
$\mathbf{K}_t, \mathbf{T}_{wc,t}$ & Camera intrinsics and 6-DoF camera-to-world pose $(\mathbf{R}_{wc,t}, \mathbf{c}_t)$ \\
$\mathbf{z}_k, \mathbf{a}_k$ & Joint 48-channel multimodal latent block $k$ and calibrated Pl\"ucker ray-map action \\
$\mathcal{M}_{t^\ast}$ & Incremental 4D Gaussian scene committed through scene timestamp $t^\ast$ \\
$\pi = (\mathbf{K}_\pi, \mathbf{T}_{wc,\pi})$ & Arbitrary virtual query camera pose and intrinsics \\
$H, a, \gamma$ & Raster binary hole mask, accumulated opacity, and learned history-copy gate \\
$c, v_d, u$ & Multi-source historical consensus, past-dynamic veto, and effective pixel uncertainty \\
\bottomrule
\end{tabularx}
\end{table}

\subsection{Scene-Time and Query-Time Decoupling}
The causal generator advances logical scene time by decoding sequential synchronized multimodal frames $(\mathbf{I}_t, \mathbf{D}_t, \mathbf{M}_t, \mathbf{K}_t, \mathbf{T}_{wc,t}, \mathbf{a}_t, t)$ in lossless floating-point / PNG format (avoiding lossy video compression between generation and reconstruction). Upon accepting a new frame, the streaming mapper updates persistent static geometry, refreshes the bounded fine-appearance keyframe bank, records the current dynamic layer, and commits state $\mathcal{M}_t$. A user or downstream agent queries any committed state $t^\ast$ and virtual camera $\pi$ asynchronously: advancing $t^\ast$ while steering $\pi$ yields continuous free-viewpoint navigation, whereas holding $t^\ast$ fixed while sweeping $\pi$ isolates viewpoint parallax (\emph{bullet-time} inspection).\looseness-1

\subsection{Visibility and Causal History}
Raster visibility indicates which pixels the 4D map can render, whereas physical support counts only recorded sensor observations. At query time $t^\ast$, the refiner retrieves causal history strictly from earlier frames of the same scene and log, while current RGB, depth, semantics, and normals are zeroed inside holes $H$ and training warp correspondences use predicted depth. Refined RGB is used only for display and never enters the 4D scene map or the causal history buffer.

% ==========================================================================
\section{Causal Generator and Four-Stage Training Details}
\label{s:training}
% ==========================================================================

\subsection{Causal MMDiT and Rolling KV Cache}
The multimodal backbone inherits OmniNWM's Flux-style MMDiT design~\cite{li2025omninwm} with hidden dimension 3,072, 24 attention heads, 19 dual-stream blocks (separate visual and ray-map QKV projections with joint attention), and 38 single-stream blocks over concatenated tokens. Spatial $2\times 2$ patches map the 48-channel multimodal latent (16 channels each for RGB, normalized depth, and palette-colorized semantics from the pretrained causal 3D VAE~\cite{kong2024hunyuanvideo}) into visual tokens. For temporal block $k$, the boolean causal attention mask permits attention strictly to $\{1, \dots, k\}$, aligning each frame's Pl\"ucker ray tokens $[\mathbf{o}\times\mathbf{d}; \mathbf{d}]$ with its visual block. During streaming inference, a nine-position rolling KV cache retains one initial conditioning sink frame, seven recent history frames, and the current block, yielding constant per-frame attention complexity over 193+ frame (16\,s) rollouts. After denoising each block (4 or 2 NFE), a clean-KV refresh pass (with light context noise $\sigma_{\mathrm{ctx}}=64/1000$) updates the history cache and can be fused with the first denoising step of the next block during streaming execution.\looseness-1

\subsection{Stages 1--3: Causal Distillation}
\label{s:distillation}
\noindent\textbf{Stage 1 (Causal AR Adaptation).} Initialized from the single-view bidirectional OmniNWM teacher, the causal MMDiT is trained with teacher-forcing rectified flow matching using clean historical prefixes and velocity target $\mathbf{v}^\ast = (1 - \sigma_{\min})\boldsymbol{\epsilon} - \mathbf{z}_0$ over noisy states $\mathbf{z}_s = (1 - s)\mathbf{z}_0 + [\sigma_{\min} + (1 - \sigma_{\min})s]\boldsymbol{\epsilon}$.

\parhead{Stage 2 (Flow-Map / Consistency Init).} To enable few-step inference without precomputing expensive ODE-paired trajectories, Stage 2 samples diffusion time pairs $(s, r)$ with $0 \le r \le s \le 1$ and optimizes a mixture of diffusion (50\%), self-consistency (25\%), and finite-interval flow-map (25\%) objectives~\cite{gu2026anyflow,song2023consistency} using clean causal context, regressing $u_\theta(\mathbf{z}_s, s, r; c_k) + (s - r)\frac{\mathrm{d}u_\theta}{\mathrm{d}s}$ toward $\mathbf{v}^\ast$ with detached finite-difference local velocities.

\parhead{Stage 3 (Self-Forcing Asymmetric DMD).} To eliminate autoregressive exposure bias, the four-step causal student unrolls 65-frame (17-latent) trajectories on-policy along the Euler schedule $[1000, 750, 500, 250] \to 0$ using its own KV-cached predictions. Rather than differentiating only the final step, each rollout randomly selects one denoising step shared across latent blocks to retain network gradients, while subsequent Euler steps propagate gradients straight-through with stop-gradient velocities ($\mathbf{z}_{i+1} = \mathbf{z}_i - \Delta t_i \operatorname{sg}(\mathbf{v}_\theta(\mathbf{z}_i))$). Because the frozen bidirectional teacher ($s_{\mathrm{real}}$) and trainable bidirectional critic ($s_{\mathrm{fake}}$, updated at a 5:1 critic-to-generator ratio) operate on 33-frame (9-latent) clips, each 17-latent rollout is split into two overlapping 9-latent windows joined at latent index 8, where the second window's starting latent undergoes a VAE decode--re-encode handoff to match the canonical first-frame latent representation. The DMD gradient uses standard per-sample mean-absolute normalization $\operatorname{mean}(|\mathbf{z}_{\mathrm{gen}} - \hat{\mathbf{z}}_{0,\mathrm{real}}|)$~\cite{yin2024dmd}. Every 10 generator updates (50 total critic/generator steps), a 33-frame real-data flow-map/consistency anchor step (weight 0.5) replaces the DMD update to anchor the multimodal distribution and curb long-horizon drift.

\subsection{Stage 4: Geometry-Protected FD Calibration}
\label{s:calibration}
Algorithm~\ref{alg:stage4_fd} formalizes Stage 4 post-DMD calibration. To cover the wide driving aspect ratio without distorting street geometry, a frozen ImageNet-pretrained ConvNeXt-tiny encoder $\psi(\cdot)$~\cite{liu2022convnext} extracts 768-dimensional pre-logit features over three spatial crops per frame (resizing the shorter side to 236 and cropping $224\times 224$) and averages them across crops and frames. Current clip features replace the oldest batch entries in a fixed-size ($M=4{,}096$) detached FIFO feature queue $\mathcal{Q}$ (prefilled from the frozen Stage 3 EMA generator) to estimate unbiased empirical moments $(\boldsymbol{\mu}_g, \boldsymbol{\Sigma}_g)$ against precomputed real nuScenes training moments $(\boldsymbol{\mu}_r, \boldsymbol{\Sigma}_r)$, and the FD objective is scale-normalized via a detached denominator, $\mathcal{L}_{\mathrm{FD}} = D_{\mathrm{FD}} / (\operatorname{sg}(D_{\mathrm{FD}}) + 0.01)$.

To preserve metric geometry and semantic boundaries while optimizing visual realism, we evaluate paired depth and semantic protection losses every second update ($\mathcal{L}_{\mathrm{protect}} = 0.04\,\mathcal{L}_d + 0.08\,\mathcal{L}_s$, with $\mathcal{L}_d = \mathcal{L}_{\mathrm{L1}} + 0.1\,\mathcal{L}_{\log} + 0.1\,\mathcal{L}_{\mathrm{grad}}$ and $\mathcal{L}_s = \mathcal{L}_{\mathrm{CE}} + 0.1\,\mathcal{L}_{\mathrm{RGB}}$) alongside $\mathcal{L}_{\mathrm{FD}}$ and apply \emph{FD-primary asymmetric gradient projection} at the final shared MMDiT hidden representation $\mathbf{h}$ (before modality-specific output projection). Only the auxiliary gradient is projected when conflicting ($\langle \mathbf{g}_{\mathrm{aux}}, \mathbf{g}_{\mathrm{FD}} \rangle < 0$), and its norm is capped at $\tau = 0.25$ of the weighted FD gradient norm. To obtain our two-step model (NFE\,=\,2, schedule $[1000, 350] \to 0$), we further distill the calibrated four-step student via two-step trajectory distillation, combined with checkpoint weight averaging and hard-case resampling focused on high-speed and sharp-turn segments. Table~\ref{tab:s_hparams} lists the complete training hyperparameters across all four stages.

\begin{algorithm}[!t]
\caption{Stage 4 Geometry-Protected ConvNeXt FD Calibration with Asymmetric Gradient Projection}
\label{alg:stage4_fd}
\begin{algorithmic}[1]
\Require Stage 3 EMA student $G_\theta$, frozen ConvNeXt-tiny $\psi$, reference moments $(\boldsymbol{\mu}_r, \boldsymbol{\Sigma}_r)$, queue size $M=4096$, cap $\tau=0.25$
\State Prefill detached FIFO feature queue $\mathcal{Q}$ of size $M$ via inference-mode causal rollouts of frozen $G_{\theta_0}$
\For{each training step $t$}
    \State Sample batch $(c, \mathbf{a}_{1:K}, \mathbf{D}^{\mathrm{gt}}, \mathbf{M}^{\mathrm{gt}})$
    \State Roll out four-step causal student $G_\theta$ with rolling KV cache (gradients retained on final NFE per block) to obtain shared representation $\mathbf{h}$ and decoded $(\hat{\mathbf{I}}, \hat{\mathbf{D}}, \hat{\mathbf{M}})$
    \State Extract 3-crop features $\mathbf{f} = \frac{1}{3T}\sum_{\tau,c} \psi(\mathcal{C}_c(\hat{\mathbf{I}}_\tau))$
    \State Form pool $\mathcal{P}$ by replacing oldest entries in $\operatorname{sg}(\mathcal{Q})$ with $\mathbf{f}$
    \State Compute $(\boldsymbol{\mu}_g, \boldsymbol{\Sigma}_g)$ over $\mathcal{P}$, raw $D_{\mathrm{FD}}$ via Eq.~(9), and $\mathcal{L}_{\mathrm{FD}} = D_{\mathrm{FD}} / (\operatorname{sg}(D_{\mathrm{FD}}) + 0.01)$
    \State $\mathbf{g}_{\mathrm{FD}} \gets \nabla_{\mathbf{h}} \mathcal{L}_{\mathrm{FD}}$; every 2nd step compute $\mathcal{L}_{\mathrm{protect}} = 0.04\mathcal{L}_d + 0.08\mathcal{L}_s$ and $\mathbf{g}_{\mathrm{aux}} \gets \nabla_{\mathbf{h}} \mathcal{L}_{\mathrm{protect}}$ (else $\mathbf{g}_{\mathrm{aux}} \gets \mathbf{0}$)
    \If{$\langle \mathbf{g}_{\mathrm{aux}}, \mathbf{g}_{\mathrm{FD}} \rangle < 0$}
        \State $\mathbf{g}_{\mathrm{aux}} \gets \mathbf{g}_{\mathrm{aux}} - \dfrac{\langle \mathbf{g}_{\mathrm{aux}}, \mathbf{g}_{\mathrm{FD}} \rangle}{\|\mathbf{g}_{\mathrm{FD}}\|_2^2 + \varepsilon}\mathbf{g}_{\mathrm{FD}}$
    \EndIf
    \State $\mathbf{g}_{\mathrm{aux}} \gets \mathbf{g}_{\mathrm{aux}} \cdot \min\!\left(1,\, \dfrac{\tau \|\mathbf{g}_{\mathrm{FD}}\|_2}{\|\mathbf{g}_{\mathrm{aux}}\|_2 + \varepsilon}\right)$
    \State Backpropagate $\mathbf{g}_{\mathrm{FD}} + \mathbf{g}_{\mathrm{aux}}$ from $\mathbf{h}$ to $\theta$; update $\theta$ and EMA
    \State Enqueue $\operatorname{sg}(\mathbf{f})$ into $\mathcal{Q}$ (evicting oldest entries)
\EndFor
\end{algorithmic}
\end{algorithm}

\begin{table}[!t]
\centering
\caption{Hyperparameter summary across the four causal generation stages.}
\label{tab:s_hparams}
\footnotesize\setlength{\tabcolsep}{2.7pt}
\begin{tabular}{lcccc}
\toprule
Setting & Stage 1 & Stage 2 & Stage 3 & Stage 4 \\
\midrule
Resolution & \multicolumn{4}{c}{$448\times 800$ (front camera)} \\
Training Frames & 33 & 49 & 65 & 65 \\
Inference NFE & 50 & 4 & 4 & 4 / 2 \\
Training Context & Clean prefix & Clean prefix & Self-rollout & Self-rollout \\
KV Pos.\ (S+H+C) & -- & -- & 1+7+1 & 1+7+1 \\
Optimizer & \multicolumn{4}{c}{AdamW (BF16)} \\
Generator Base LR & $1\times 10^{-6}$ & $2\times 10^{-6}$ & $1\times 10^{-6}$ & $5\times 10^{-7}$ \\
Critic Base LR & -- & -- & $3\times 10^{-7}$ & -- \\
Weight Decay & 0 & 0 & 0.01 & 0.01 \\
Generator EMA & -- & 0.999 & 0.950 & 0.985 \\
Global Batch (clips) & 16 & 80 & 20 & 20 \\
FD Queue / Cap & -- & -- & -- & 4,096 / 0.25 \\
\bottomrule
\end{tabular}
\end{table}

% ==========================================================================
\section{Streaming 4D Reconstruction and Refiner}
\label{s:reconstruction}
% ==========================================================================

\subsection{4D Gaussian Construction and Fusion}
For each non-sky pixel with metric depth $d \in (1, 80)$\,m, world coordinates $\mathbf{X} = \mathbf{R}_{wc,t}(d\mathbf{K}_t^{-1}[\mathbf{u}, 1]^\top) + \mathbf{c}_t$ lift points into two complementary static layers after reliability filtering (rejecting edges where relative central gradient $g \ge 0.08$ or $w < 0.15$): the persistent static geometry layer stores voxel-aggregated, surface-aligned Gaussians oriented by finite-difference depth normals (stride 3 by default), whereas the recent pixel-aligned fine appearance bank (up to four causal static keyframes, 140\,K-point budget) uses dense camera-aligned pixel-level Gaussians with unit-stride scales $s_x = 0.5d/f_x$, $s_y = 0.5d/f_y$, and $s_z = 0.02\min(s_x, s_y)$ and opacity $0.995$. Historical primitives projecting onto visible current geometry within $\max(0.25, 0.025d)$\,m are suppressed, while coarse persistent static history uses half opacity and caps Gaussian scale at 0.25\,m so recent fine texture dominates where available and persistent geometry fills disocclusions.

\subsection{27-Channel Causal Refiner Input Layout}
\label{s:refiner_input}
Let $H$ denote the binary hole mask and $a$ the rasterized opacity. The known-input mask is $Q = \neg H \cap \{a > 0.5\}$. Current RGB, depth, semantics, opacity, and unit normals (computed over 5-pixel valid-depth stencils) are strictly zeroed outside $Q$. Table~\ref{tab:s_refiner_channels} specifies the exact 27-channel tensor constructed on GPU prior to the single-pass refiner. Depth edges $E_D$ trigger where the local $3\times 3$ depth range exceeds $\max(0.1, 0.035D)$\,m. Photometric disagreement against valid history is $u_p = QV \min(1, \|\mathbf{I}_0 - \mathbf{I}_H\|_1 / 0.6)$, giving $u_0 = \max\{1 - \operatorname{clip}(a,0,1), E_D, u_p\}$ (with $u_0 = 1$ inside $H$).

\begin{table}[!t]
\centering
\caption{Zero-based channel specification of the 27-channel causal RGB refiner input tensor.}
\label{tab:s_refiner_channels}
\footnotesize\setlength{\tabcolsep}{4pt}
\begin{tabularx}{\columnwidth}{lX}
\toprule
Channels & Quantity \\
\midrule
0--2 & Current rasterized RGB, normalized to $[0, 1]$ \\
3 & Normalized metric depth, $\log(1 + D) / \log 81$ \\
4--12 & Nine-class semantic one-hot indicators \\
13, 14 & Current raster opacity $a$ and binary hole mask $H$ \\
15--17 & Depth-derived surface unit normal \\
18--20 & Reprojected causal historical RGB $\mathbf{I}_H \in [0, 1]$ \\
21 & Raw historical validity indicator $V$ \\
22 & Relative depth residual $(D_h - D)/\max(D, 1)$, clipped to $[-1, 1]$ \\
23, 24 & Two-source historical consensus $c$ and past-dynamic veto $v_d$ \\
25, 26 & Input uncertainty $u_0$ and depth-discontinuity edge mask $E_D$ \\
\bottomrule
\end{tabularx}
\end{table}

\subsection{Architecture, Augmentation, and Loss}
\label{s:refiner_training}
The 1,103,480-parameter base refiner performs $2\times$ pixel-unshuffle ($27 \to 108$), a $1\times 1$ projection to 24 channels, four encoder stages (widths 24/48/96/192, two $3\times 3$ Conv--SiLU layers per stage with average pooling), three skip-connected nearest-neighbor decoder stages (widths 96/48/24), and a final $1\times 1$ head with $2\times$ pixel-shuffle producing 8 channels ($\mathbf{I}_N, \mathbf{r}, g, q$). Appending a 10,939-parameter \emph{band-pass texture refinement head} (BP Tex.) yields the final 1,114,419-parameter (1.11\,M) model in Table~\ref{tab:s_refiner_variants}. Given the 8-channel input $\mathbf{X}_{\mathrm{tex}} = [\mathbf{I}_B, H, \mathbf{I}_H \cdot v, v]$ (base refined RGB, hole mask, valid reprojected history, and validity), parallel 16-channel local and 24-channel context branches predict $\mathbf{T} = \tanh(f_{\mathrm{tex}}(\mathbf{X}_{\mathrm{tex}}))$ and apply a zero-mean high-frequency residual strictly inside holes:\looseness-1
{\small\begin{equation}
\begin{aligned}
\Delta\mathbf{I}_{\mathrm{tex}} &= \tfrac{12}{255}\operatorname{clip}\!\big(\mathbf{T} - \operatorname{AvgPool}_{9\times 9}(\mathbf{T}), -1, 1\big), \\
\hat{\mathbf{I}}_{\mathrm{final}} &= \operatorname{clip}\!\big(\mathbf{I}_B + H\,\Delta\mathbf{I}_{\mathrm{tex}}, 0, 1\big).
\end{aligned}
\label{eq:s_bp_tex}
\end{equation}}
The base refiner stays frozen while $f_{\mathrm{tex}}$ is adapted for 16 AdamW updates with masked L1 and edge supervision.

Training uses 16 disjoint training logs (336 native capture times, 6,048 derived input variants, 4,032 static temporal pairs) with AdamW ($\beta_1=0.9, \beta_2=0.999$, weight decay $10^{-4}$, gradient clip 1.0, cosine learning rate $2\times 10^{-4} \to 2\times 10^{-5}$ over 10,000 updates, FP16 AMP, two full $448\times 800$ time pairs per update). Beyond six base corruption families (local holes, rendering/geometry jitter, appearance errors, degraded history, temporal noise, large causal holes), twelve boundary recipes cover single-edge strips, slanted wedges, and opposing-edge strips at 10/25/40/60\% area across all four image borders under intact, half-hidden, or absent history.

For normalized target RGB $\mathbf{Y}$ and $\rho(e) = \sqrt{e^2 + 10^{-6}}$, the per-frame image objective is:
\begin{equation}
\begin{aligned}
\mathcal{L}_{\mathrm{img}} =\;& L_h + 0.5 L_p + 0.5 L_{cp} + 0.1 L_{id} \\
&+ 0.25 L_d + 0.2 L_g + 0.1 L_s,
\end{aligned}
\label{eq:s_img_loss}
\end{equation}
combining masked Charbonnier errors on holes ($L_h$), visible pixels ($L_p$), synthetically perturbed visible pixels ($L_{cp}$), and target dynamic classes ($L_d$), an L1 identity penalty ($L_{id}$) on low-uncertainty clean pixels ($u < 0.2$ and $\|\mathbf{I}_0 - \mathbf{Y}\|_\infty \le 2/255$), full-image horizontal/vertical gradient L1 error ($L_g$), and $3\times 3$ structural dissimilarity ($L_s$). The paired objective averages both frames' image losses plus $0.1 \mathcal{L}_{\mathrm{temp}}$ over valid static warp correspondences $\Omega$ constructed strictly from input-derived geometry.

% ==========================================================================
\section{Front-View Occupancy and LiDAR}
\label{s:sensors}
% ==========================================================================

\subsection{Occupancy Baselines}
For comparisons across generators, we apply the same frozen sensor heads to their outputs. For OmniDreams~\cite{basant2026omnidreams}, Depth Anything V2~\cite{yang2024dav2} and SegFormer-B0~\cite{xie2021segformer} supply depth and semantics from generated RGB. We compare separate residual adapters (Adapters) with our joint occupancy and LiDAR head (Ours) on identical four-step rollouts.

\parhead{Base Mapper.}
We lift RGB, depth, and semantic predictions to a $200\times200\times16$ grid of 0.5\,m voxels with origin $(-50,-50,-5)$\,m. The 22 channels encode a surface hit $h$, traversed free space $f$, log hit count, mean RGB, and 16 class votes $v_c$. The base mapper packs height into the channel dimension, projects to width 48, and applies four BEV residual blocks with dilations $(1,2,4,1)$. Its logits refine the geometric priors $1+3f-3h$ for empty voxels and $4v_c+h$ for class $c$. Separate geometry, color, and semantic branches supply view-conditioned features. This 61,280-parameter mapper was trained on 360 labeled keyframes from 45 training logs with cross-entropy and a binary soft-IoU loss weighted by 0.5~\cite{wei2023surroundocc}.

\parhead{Temporal Adapter.}
We exclude sky from the current occupancy input. For frames $j-12$ and $j-6$, we retain only predicted static classes and project both frames into the same target coordinates. We pool each grid over $4\times4\times2$ cells, then take the elementwise maximum of the two historical grids. Concatenating current evidence, historical evidence, and three normalized voxel coordinates gives 47 channels on a $50\times50\times8$ grid. Local 3D convolutions use width 32, and a stride-two branch uses width 64. We average this branch over height, process the BEV features with dilations 2 and 3, and broadcast the result back across height. After trilinear upsampling and fusion with the local features, a zero-initialized output layer predicts 17 logit corrections. Upsampling the corrections and adding them to the base logits gives the full-resolution prediction. The adapter adds 581,537 parameters for a total of 642,817.

\begin{table*}[!tp]
\centering
\caption{Front-view LiDAR evaluation across 150 nuScenes validation scenes (\%, 1\,m range tolerance). Uncalibrated omits road-plane correction; our joint head incorporates past static returns.}
\label{tab:s_spatial_readouts}
\footnotesize\setlength{\tabcolsep}{19.8pt}\renewcommand{\arraystretch}{0.94}
\begin{tabular}{lllrrr}
\toprule
& & & & \multicolumn{2}{c}{Range recall} \\
\cmidrule(lr){5-6}
Lead & Generator / input (steps) & LiDAR head & Angular IoU & 1--50\,m & 1--10\,m \\
\midrule
Recorded & Camera RGB & Direct projection & 45.12 & 6.39 & 3.19 \\
 & Camera RGB & Frozen head & 63.96 & 32.49 & 63.14 \\
\midrule
2.7\,s & \system{} (4) & DAV2 projection & 43.95 & 7.08 & 5.34 \\
 & \system{} (4) & Joint projection & 47.97 & 44.23 & 68.21 \\
 & \system{} (4) & Uncalibrated & 63.32 & 38.36 & 61.77 \\
 & Released OmniNWM (50) & Frozen head & 63.48 & 48.66 & 80.75 \\
 & Causal Teacher (50) & Frozen head & 63.74 & 48.10 & 79.71 \\
 & \system{} (4) & Frozen head & 63.52 & 48.13 & 81.83 \\
 & \system{} (4) & Adapters & 66.60 & 48.92 & 76.68 \\
\rowcolor{rowhl}
 & \system{} (4) & Ours & \textbf{74.48} & \textbf{53.74} & \textbf{85.24} \\
\midrule
16\,s & \system{} (4) & DAV2 projection & 42.20 & 8.76 & 7.56 \\
 & \system{} (4) & Joint projection & 45.99 & 36.93 & 63.02 \\
 & \system{} (4) & Uncalibrated & 60.40 & 31.71 & 56.43 \\
 & OmniDreams (2) + DAV2/SF & Frozen head & 55.75 & 21.92 & 42.45 \\
 & Released OmniNWM (50) & Frozen head & 59.38 & \textbf{45.49} & \textbf{81.80} \\
 & Causal Teacher (50) & Frozen head & 59.95 & 37.05 & 67.59 \\
 & \system{} (4) & Frozen head & 60.51 & 41.51 & 75.88 \\
 & \system{} (4) & Adapters & 62.93 & 41.53 & 71.84 \\
\rowcolor{rowhl}
 & \system{} (4) & Ours & \textbf{69.50} & 43.86 & 78.12 \\
\bottomrule
\end{tabular}
\end{table*}

\subsection{Single-Frame LiDAR Baselines}
The base model bins current-frame depth samples into $1^\circ\times1^\circ$ cells. A 3,494-parameter MLP uses per-ray geometry and an elevation bias. An 8,738-parameter CNN adds corrections from image and geometric features on a $44\times360$ polar grid. Both networks remain frozen.

The adapter concatenates 16 polar channels with a normalized range and a candidate mask. A bin is eligible if it lies within two grid cells of projected depth support, accounting for azimuth wraparound. Supported bins use the base logit and range. Other eligible bins start at logit $-3$ and inherit the range of the nearest supported bin. Four 64-channel residual blocks use circular azimuth padding and dilations $(1,2,4,1)$. For base logit $b$ and range $r$, the two output channels $u,v$ give
\begin{equation}
\hat b=b+u,\qquad \hat r=\operatorname{clip}_{[1,50]}(r+6\tanh v).
\end{equation}
We back-project eligible cells with $\hat b\geq0$ along the cell-center directions. For road pixels with predicted range below 10\,m and a downward ray, the fixed calibration moves the range 71.16\% of the way toward the road-plane intersection if this intersection lies within 1--16\,m. The adapter adds 149,314 parameters for a total of 161,546.

\subsection{Training the Residual Adapters}
We form 17-frame clips from the nuScenes training split, using the four-step Stage~4 generator and recorded ego motion. Frames 4, 10, and 16 provide temporal inputs for the generated branch. The last frame is paired with the measured sweep and SurroundOcc label. We use 252 targets from 36 logs for adaptation and 49 targets from seven separate logs for model selection. The split applies to the adapters. The frozen bases had previously seen recorded inputs from these training logs.

We optimize both adapters with AdamW at $2.5\times10^{-4}$ for 4,000 updates, using two targets per update and clipping the gradient norm at 2. The first 400 updates draw recorded inputs from 64 targets. The next 600 use 36 paired targets, followed by 3,000 updates on all 252. After warm-up each mixed batch contains one recorded and one generated input. The recorded-only control uses the same initialization, target order, and schedule. The full mixed run sees 4,400 recorded and 3,600 generated inputs. Only the generated occupancy inputs carry static history.

The training objective for a voxel-logit correction volume $\Delta Z$ is
\begin{equation}
\mathcal L = \mathcal L_{\mathrm{CE}}+0.004\,\operatorname{mean}(\Delta Z^2)
+\mathcal L_{\mathrm{hit}}+0.3\,\mathcal L_{\mathrm{range}}.
\end{equation}
Per target we sample 3,072 valid voxels uniformly and 1,024 from occupied and class-balanced pools for cross-entropy. The hit loss is binary cross-entropy over eligible polar bins. The range loss is smooth L1 over eligible bins with a measured return in 1--50\,m. We evaluate every 1,000 updates on held-out training targets. We select update 4,000 for occupancy and 3,000 for the single-frame LiDAR baseline.

\begin{table*}[!tp]
\centering
\caption{Per-class front-frustum 3D occupancy IoU (\%) on 150 nuScenes validation scenes (SurroundOcc~\cite{wei2023surroundocc}): all 16 occupied classes at 2.7\,s and five dominant static classes at 16\,s.}
\label{tab:s_occ_perclass}
\footnotesize\renewcommand{\arraystretch}{0.94}
\begin{minipage}[t]{0.60\textwidth}\centering
\textit{(a) 2.7\,s}\par\smallskip
\setlength{\tabcolsep}{4.8pt}
\begin{tabular}{lrr@{\hspace{14pt}}lrr}
\toprule
Class & Adapters & Ours & Class & Adapters & Ours \\
\midrule
Barrier & 0.68 & 9.58 & Trailer & 0.01 & 0.30 \\
Bicycle & 0.00 & 0.00 & Truck & 4.79 & 9.10 \\
Bus & 3.82 & 8.61 & Drivable & 22.21 & 33.02 \\
Car & 5.92 & 9.16 & Other flat & 1.02 & 15.49 \\
Constr.~veh. & 0.04 & 2.83 & Sidewalk & 9.69 & 16.16 \\
Motorcycle & 0.00 & 1.99 & Terrain & 8.49 & 15.05 \\
Pedestrian & 1.04 & 2.36 & Manmade & 5.99 & 9.22 \\
Traffic cone & 0.06 & 3.59 & Vegetation & 10.10 & 14.51 \\
\bottomrule
\end{tabular}
\end{minipage}\hfill
\begin{minipage}[t]{0.36\textwidth}\centering
\textit{(b) 16\,s}\par\smallskip
\setlength{\tabcolsep}{7pt}
\begin{tabular}{lrr}
\toprule
Class & Adapters & Ours \\
\midrule
Drivable & 16.52 & 22.49 \\
Sidewalk & 5.19 & 7.03 \\
Terrain & 4.25 & 6.01 \\
Manmade & 2.99 & 3.91 \\
Vegetation & 4.71 & 4.95 \\
\bottomrule
\end{tabular}
\end{minipage}
\end{table*}

\begin{table*}[!tp]
\centering
\caption{Paired comparison of separate residual adapters vs.\ our joint sensor head (\%, percentage-point gains). Brackets at 2.7\,s give 95\% bootstrap CIs (10,000 samples across 18 logs).}
\label{tab:s_front_paired}
\footnotesize\setlength{\tabcolsep}{16pt}\renewcommand{\arraystretch}{0.94}
\begin{tabular}{lrrrrrr}
\toprule
& \multicolumn{3}{c}{2.7\,s} & \multicolumn{3}{c}{16\,s} \\
\cmidrule(lr){2-4}\cmidrule(lr){5-7}
Metric & Adapters & Ours & Gain [95\% CI] & Adapters & Ours & Gain \\
\midrule
SC IoU & 24.62 & 29.60 & $+4.98\;[2.78,7.51]$ & 17.49 & 20.97 & $+3.48$ \\
SSC mIoU & 4.62 & 9.44 & $+4.82\;[3.91,5.85]$ & 2.35 & 3.69 & $+1.34$ \\
Angular IoU & 66.60 & 74.48 & $+7.88\;[6.15,9.46]$ & 62.93 & 69.50 & $+6.57$ \\
Recall (1--50\,m) & 48.92 & 53.74 & $+4.81\;[3.61,5.86]$ & 41.53 & 43.86 & $+2.33$ \\
Recall (1--10\,m) & 76.68 & 85.24 & $+8.56\;[5.88,10.61]$ & 71.84 & 78.12 & $+6.28$ \\
\bottomrule
\end{tabular}
\end{table*}

\begin{table*}[!tp]
\renewcommand{\arraystretch}{0.92}
\begin{minipage}[t]{\columnwidth}
\centering
\caption{Controlled feature-encoder study for FD calibration on nuScenes RGB generation (single-step pilot).}
\label{tab:s_fd_pilot}
\footnotesize\setlength{\tabcolsep}{12.0pt}
\begin{tabular}{lcc}
\toprule
FD Feature Encoder & SSIM $\uparrow$ & FVD $\downarrow$ \\
\midrule
Baseline (No FD) & 0.345 & 83.40 \\
+ I3D FD Loss & 0.353 & 84.25 \\
\rowcolor{rowhl}
\textbf{+ ConvNeXt-tiny FD (Ours)} & \textbf{0.412} & \textbf{64.12} \\
\bottomrule
\end{tabular}
\end{minipage}\hfill
\begin{minipage}[t]{\columnwidth}
\centering
\caption{Sampling ablations for the 50-step conference model~\cite{li2025omninwm} across rollout lengths (FVD $\downarrow$).}
\label{tab:s_sampling_variants}
\footnotesize\setlength{\tabcolsep}{4.8pt}
\begin{tabular}{lrrrrr}
\toprule
Sampling Strategy & 17 & 33 & 65 & 129 & 201 \\
\midrule
Pure Autoregression & 26.79 & 59.64 & 102.79 & 249.74 & 386.72 \\
Scheduled Sampling & 25.10 & 36.82 & 58.45 & 115.30 & 178.65 \\
OmniNWM (6-View) & \textbf{23.63} & \textbf{24.14} & \textbf{24.72} & \textbf{25.05} & \textbf{25.22} \\
\bottomrule
\end{tabular}
\end{minipage}
\end{table*}

\subsection{Joint Sensor Model}
\label{s:joint_spatial}

The joint head has 26.96\,M parameters. Its shared visual encoder uses eight blocks from DINOv3 ViT-S+/16~\cite{simeoni2025dinov3} at $288\times512$. A stride-4 branch processes RGB, metric depth, and semantics at the original $448\times800$ resolution to retain boundary detail. Sky and invalid depths are masked before projection.

\parhead{Occupancy.}
We lift image features and their signed depth offsets to the forward half of the voxel grid. Each 3D residual block factors the convolution into a $3\times3\times1$ spatial kernel and a $1\times1\times3$ vertical kernel. A 96-channel BEV ConvGRU aligns scene features across time using ego motion. The decoder predicts logits on $200\times100\times16$ voxels at 0.5\,m resolution and adds a geometric free-space prior. Where both frames predict a static class, we blend the current and aligned previous logits with weights 0.75 and 0.25.

\parhead{LiDAR.}
A polar U-Net operates on 44 elevation bins and 180 azimuth bins covering the front half-plane at $1^\circ$ resolution. It combines 32 visual and 13 geometric channels with the reprojected hit mask and ranges of previous static returns. The decoder corrects the hit logit and adjusts the initial range by at most 8\,m. We score the returns that project into the front image.

\parhead{Training.}
We first pretrain on 28,130 recorded frames and then fine-tune on a mixture of recorded data and 8,219 generated keyframes sampled from four- and two-step rollouts. Across both stages, a larger sensor teacher supervises image features, voxel class probabilities, and polar LiDAR predictions.

\parhead{Inference.}
The joint head runs at a median latency of 11.04\,ms per frame (90.58\,Hz) on a single inference accelerator. Timing measures synchronized per-frame prediction on pre-generated inputs (excluding the initial warm-up frame) across ten 193-frame rollouts, exporting the dense occupancy grid at the final frame.\looseness-1

% ==========================================================================
\section{Extended Quantitative Results and Ablations}
\label{s:extended_results}
% ==========================================================================

\noindent\textbf{Generation Throughput.} Table~\ref{tab:sota_video} of the main paper counts one synchronized camera set per frame. The baseline column lists published H100 timings~\cite{mittal2026orbis2} and eight-H100 rates, reporting single-GPU rates for the first 16 rows (BEVControl through DriveDreamer-2) and eight-GPU rates for MagicDrive-V2, OmniNWM (6-View), the single-view causal teacher, and OmniDreams (13.50\,FPS). For steady-state BF16 RGB streaming at $448\times 800$ with the native VAE on eight NVIDIA H100 SXM5 GPUs, \system{} achieves 19.2\,FPS at four steps (208.3\,ms per four-frame block: 187.3\,ms denoising and 21.0\,ms VAE decoding) and 31.5\,FPS at two steps (127.1\,ms: 106.1\,ms denoising and 21.0\,ms VAE decoding), a $1.64\times$ speedup. Each block timing covers denoising (including the fused clean-KV refresh pass) and RGB decoding only, excluding downstream 4D mapping and 3D sensor branches; decoding all three modalities (RGB, depth, and semantics) with the native VAE reaches 15.9 and 23.5\,FPS at four and two steps, respectively.

\subsection{Front-View Sensor Evaluation}
\label{s:front_eval}

We score one matched endpoint per horizon in each of the 150 nuScenes validation scenes, where frames 4--36 and 0--192 yield median leads of 2.65 and 16.00\,s, respectively. Because the 33-frame OmniDreams prefix ends at frame 32, only its 16\,s endpoint aligns with the measured sweep. The joint head starts from an empty recurrent state and processes all 33 or 193 frames sequentially at 12\,Hz, whereas the residual adapters take three frames over the final second for occupancy and the final frame for LiDAR.

\parhead{Common Field of View.}
For occupancy, we project the centers of all 0.5\,m SurroundOcc voxels into the front camera to form a shared geometric frustum mask (including occluded voxels, independent of predicted depth) and exclude unlabeled/ignored ground-truth voxels (label 255). We pool confusion matrices across all 150 scenes to compute binary SC IoU and 16-class SSC mIoU. For LiDAR, angular intersections and unions are pooled over in-image polar bins, and range recall counts measured bins whose predicted range falls within 1\,m over 1--50\,m and 1--10\,m intervals.

On the same 16\,s front-camera frustum across the 150 validation scenes, OmniDreams with DAV2/SF and the frozen baseline occupancy head achieves 11.8\% SC IoU, compared with 20.97\% for our joint head ($1.78\times$, as summarized in Fig.~1 of the main paper).

\parhead{Effect of the Sensor Model.}
With a common frozen LiDAR head, switching from OmniDreams to our four-step generator raises 16\,s front range recall from 21.92\% to 41.51\% (Table~\ref{tab:s_spatial_readouts}). On the same four-step rollouts, our joint head reaches 43.86\% recall overall and 78.12\% at 1--10\,m. At 16\,s, drivable-surface IoU rises from 16.52\% with the residual adapters to 22.49\% (Table~\ref{tab:s_occ_perclass}). Table~\ref{tab:s_front_paired} summarizes the changes across both horizons.\looseness-1

\subsection{FD Encoders and Sampling Reference}
Table~\ref{tab:s_fd_pilot} compares encoders for single-step FD calibration. ConvNeXt-tiny raises SSIM from 0.345 to 0.412 and lowers FVD from 83.40 to 64.12. I3D yields a smaller SSIM gain (0.353) and a higher FVD (84.25). Table~\ref{tab:s_sampling_variants} reports the sampling study for the 50-step conference model~\cite{li2025omninwm}. At 201 frames, structured forcing achieves 25.22 FVD, compared with 178.65 for scheduled sampling and 386.72 for autoregression.

\begin{table*}[!t]
\centering
\caption{Effect of refiner architecture and training masks across the four held-out validation logs (18 degradation recipes, equal log weighting; Query p50 on one H100 GPU at $448\times 800$).}
\label{tab:s_refiner_variants}
\footnotesize\setlength{\tabcolsep}{4.6pt}\renewcommand{\arraystretch}{0.94}
\begin{tabular}{lcccccccccc}
\toprule
\multirow{2}{*}{Refiner Variant} & \multirow{2}{*}{Params} & \multicolumn{2}{c}{Side Strip (60\%)} & \multicolumn{2}{c}{Wedge (40\%)} & \multicolumn{2}{c}{Opposing (25\%)} & \multicolumn{2}{c}{All 18 Recipes} & Query \\
\cmidrule(lr){3-4}\cmidrule(lr){5-6}\cmidrule(lr){7-8}\cmidrule(lr){9-10}\cmidrule(l){11-11}
 & (M) & MAE $\downarrow$ & LPIPS $\downarrow$ & MAE $\downarrow$ & LPIPS $\downarrow$ & MAE $\downarrow$ & LPIPS $\downarrow$ & Mean MAE $\downarrow$ & Warp Err $\downarrow$ & p50 (ms) \\
\midrule
Base Refiner (6 recipes) & 1.10 & 36.29 & 0.4860 & 31.61 & 0.3749 & 26.88 & 0.2966 & 24.99 & 8.20 & 30.72 \\
Boundary-Expanded (18) & 1.10 & 29.21 & 0.4668 & 23.42 & 0.3600 & 16.56 & 0.2789 & 19.17 & \textbf{7.72} & \textbf{30.63} \\
Bottleneck Context (18) & 1.44 & \textbf{23.52} & \textbf{0.4501} & \textbf{20.91} & 0.3514 & 18.53 & 0.2785 & 20.25 & 7.79 & 32.07 \\
\rowcolor{rowhl}
\textbf{Ours (Boundary-Exp.\ + BP Tex.)} & \textbf{1.11} & 29.17 & 0.4640 & 22.38 & \textbf{0.2976} & \textbf{14.52} & \textbf{0.2055} & \textbf{17.80} & 7.76 & 34.48 \\
\bottomrule
\end{tabular}
\end{table*}

\subsection{Refiner Variants and Query Profiling}
Table~\ref{tab:s_refiner_variants} compares our refiner architecture and training-mask variants across all 18 degradation recipes on the four held-out validation logs. Expanding training masks reduces mean hole MAE from 24.99 to 19.17 and warp error from 8.20 to 7.72, while adding the lightweight band-pass texture head (BP Tex.) further lowers mean hole MAE to 17.80 and improves LPIPS across wide-boundary masks. Boundary expansion reduces hole MAE on 16 of the 18 recipes and LPIPS on 17. The larger context model improves hole MAE on seven recipes (Table~\ref{tab:s_refiner_win}). For the boundary-expanded refiner on one A800, moving condition construction to CUDA reduces median end-to-end query latency from 178.39 to 53.75\,ms (Table~\ref{tab:s_query_profile}).

\begin{table*}[!t]
\renewcommand{\arraystretch}{0.94}
\begin{minipage}[t]{\columnwidth}
\centering
\caption{Win-rate summary across 18 held-out degradation recipes (equal log weighting; lower error wins).}
\label{tab:s_refiner_win}
\footnotesize\setlength{\tabcolsep}{4.0pt}
\begin{tabular}{llcc}
\toprule
Evaluation Split & Comparison & Hole MAE & LPIPS \\
\midrule
All 4 Logs & Boundary-Exp.\ vs.\ Base & 16 / 18 & 17 / 18 \\
All 4 Logs & +Context vs.\ Boundary-Exp. & 7 / 18 & 10 / 18 \\
Final 2 Logs & Boundary-Exp.\ vs.\ Base & 16 / 18 & 14 / 18 \\
Final 2 Logs & +Context vs.\ Boundary-Exp. & 7 / 18 & 8 / 18 \\
\bottomrule
\end{tabular}
\end{minipage}\hfill
\begin{minipage}[t]{\columnwidth}
\centering
\caption{Uncached full-query latency (p50 / p95 ms) on one NVIDIA A800 at $448\times 800$ across refiner variants.}
\label{tab:s_query_profile}
\footnotesize\setlength{\tabcolsep}{4.2pt}
\begin{tabular}{lcc}
\toprule
Refiner Variant & CPU Feat.\ (ms) & CUDA Feat.\ (ms) \\
\midrule
Base Refiner (6 rec., 1.10\,M) & 181.84 / 194.03 & 53.46 / 62.43 \\
\rowcolor{rowhl}
Boundary-Exp.\ (18 rec., 1.10\,M) & 178.39 / 190.33 & 53.75 / 61.95 \\
Boundary-Exp.\ + Context (1.44\,M) & 179.76 / 192.81 & 54.16 / 60.61 \\
\bottomrule
\end{tabular}
\end{minipage}
\end{table*}

% ==========================================================================
\section{Additional Qualitative Showcase and Failure Analysis}
\label{s:qual}
% ==========================================================================

\subsection{Qualitative Gallery}
\begin{figure*}[!t]
\centering
\includegraphics[width=0.98\textwidth]{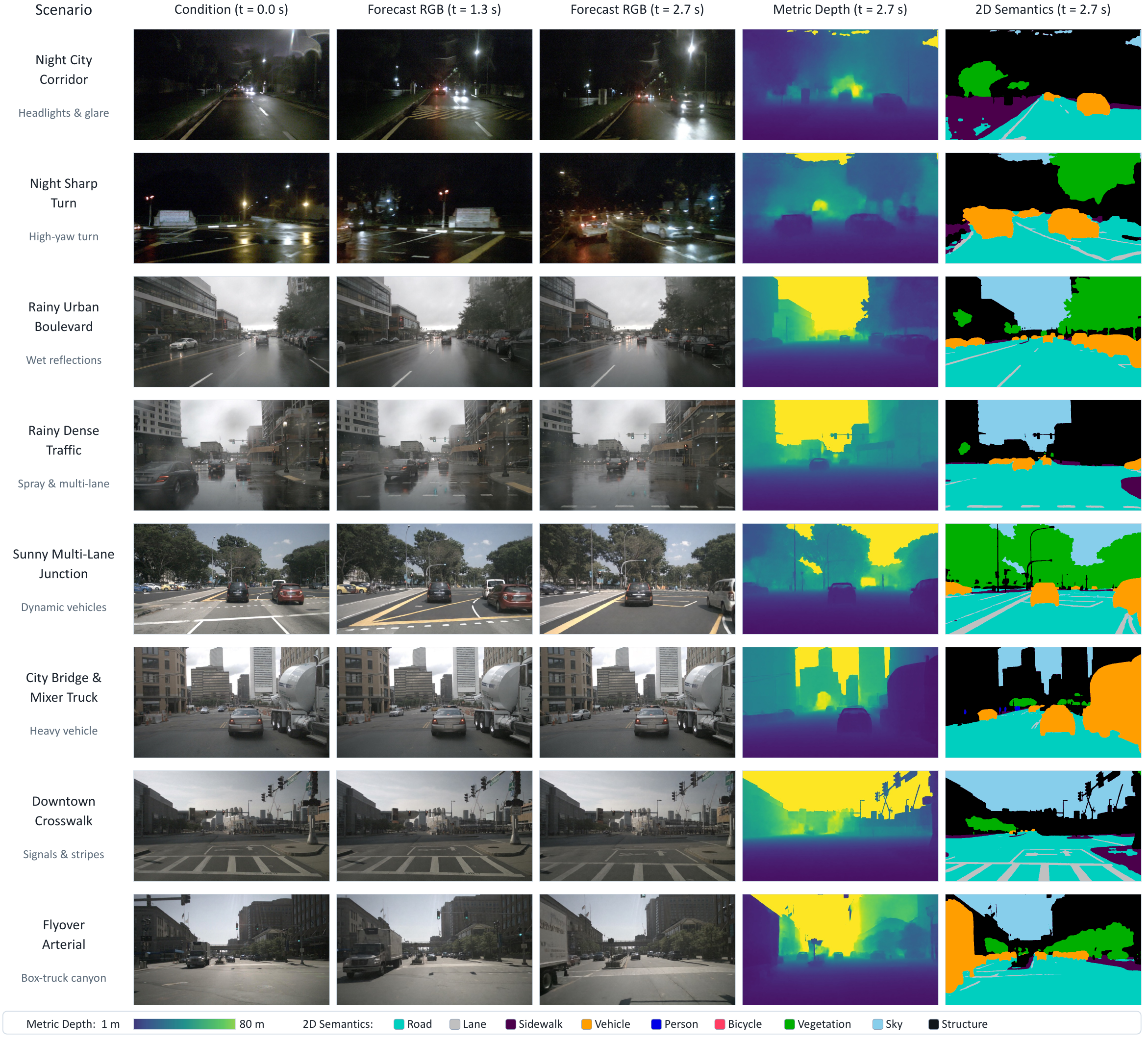}
\caption{\textbf{All-weather, day/night, and traffic-diversity gallery on nuScenes (four-step \system{}).} Across eight nighttime, rainy, and dense urban validation scenes, a single four-step rollout yields sharp RGB alongside pixel-aligned metric depth and nine-class semantics.}
\label{fig:s_gallery_nuscenes}
\end{figure*}

\begin{figure*}[!t]
\centering
\includegraphics[width=\textwidth]{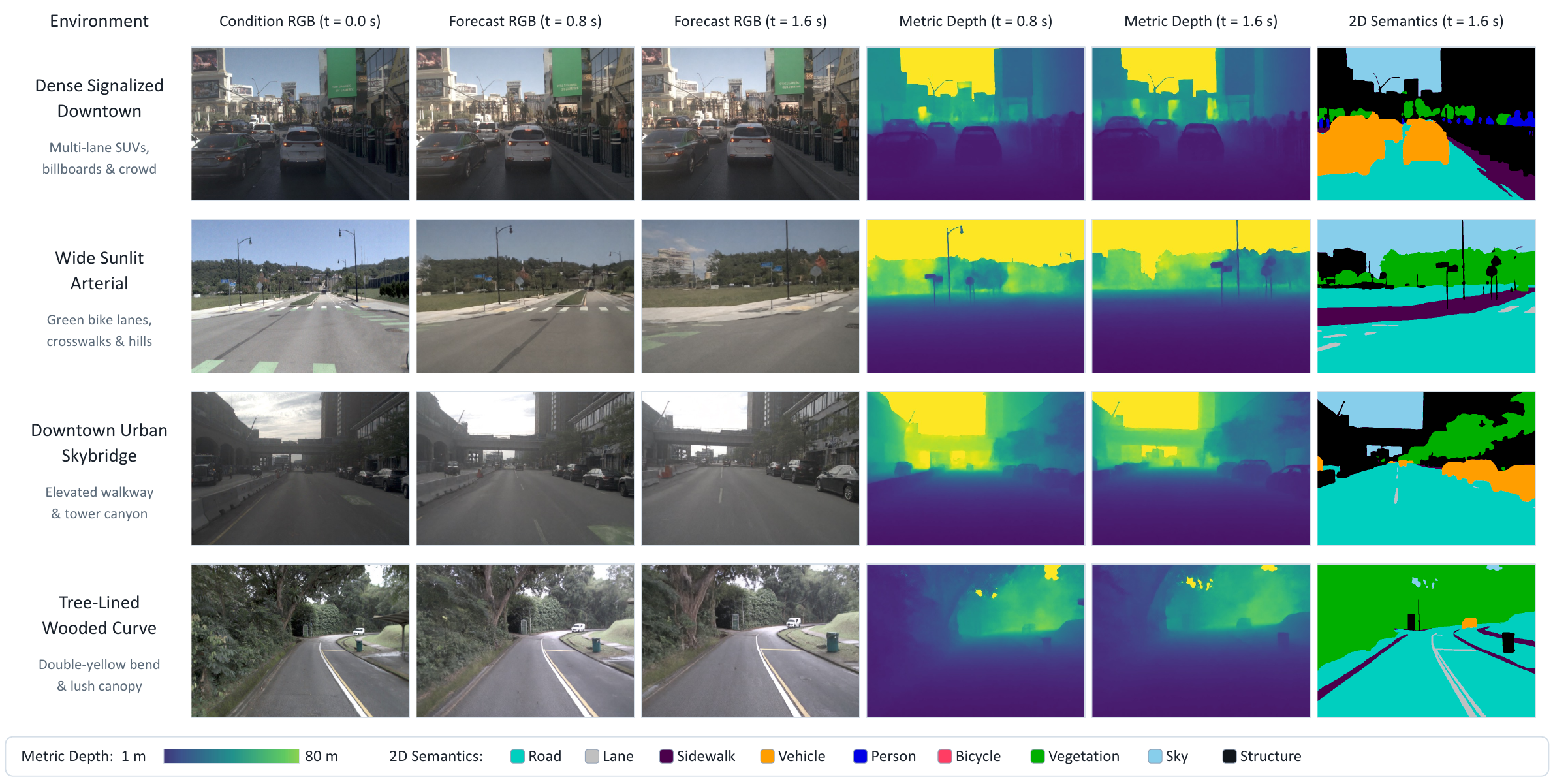}
\caption{\textbf{Zero-shot multi-city cross-rig gallery on nuPlan (four-step \system{}, no fine-tuning).} Four unseen nuPlan environments distinct from Fig.~\ref{fig:zeroshot_control} of the main paper, showing direct transfer of aligned RGB, metric depth, and 2D semantics across camera rigs.}
\label{fig:s_gallery_nuplan}
\end{figure*}

\begin{figure*}[!t]
\centering
\includegraphics[width=\textwidth]{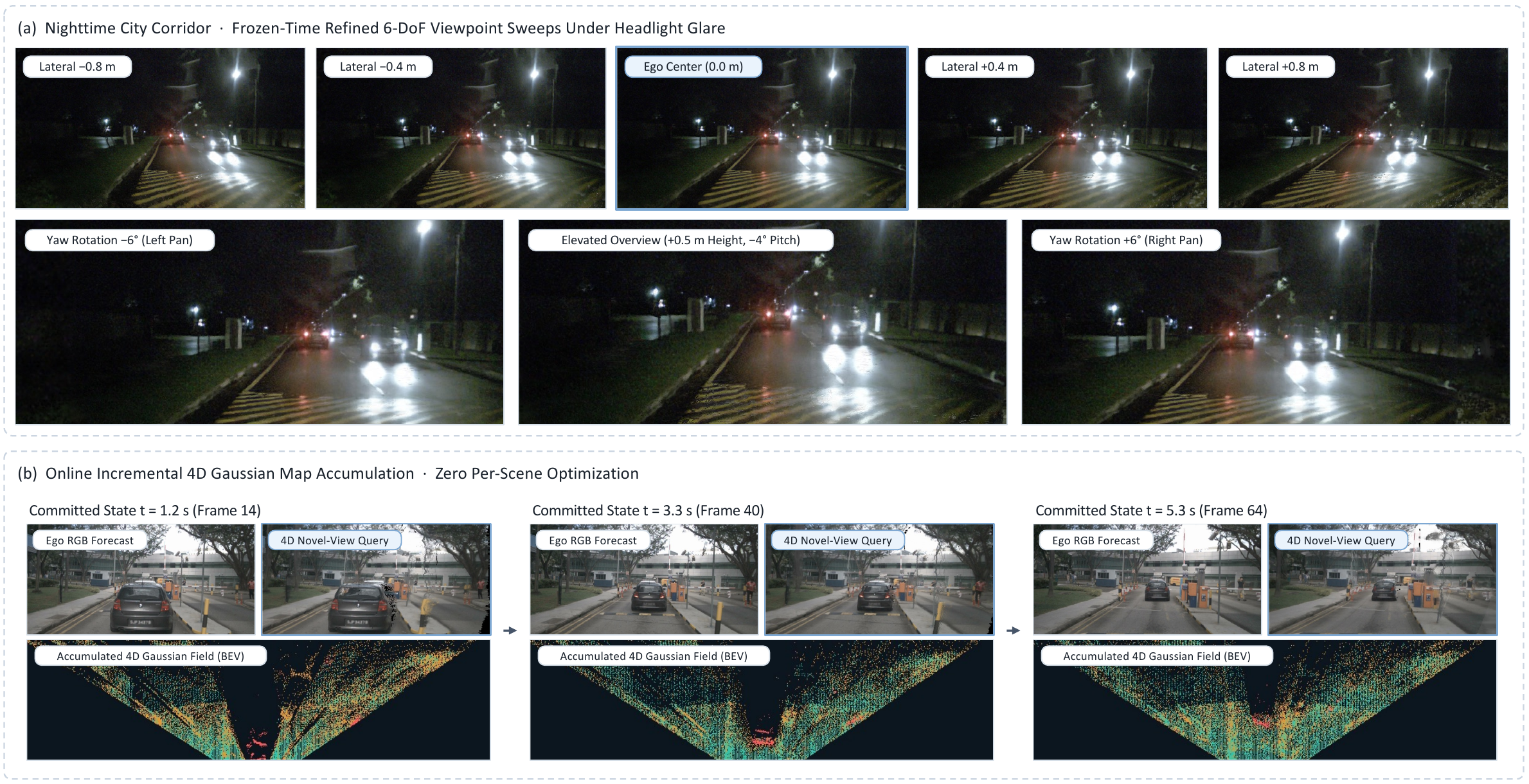}
\caption{\textbf{Refined 6-DoF interactive 4D exploration and online map accumulation.} (a) From a frozen nighttime 4DGS snapshot, our 1.11\,M refiner renders lateral ($\pm 0.8$\,m), yaw ($\pm 6^\circ$), and elevated views at 34.5\,ms without re-running diffusion. (b) Incremental 4DGS accumulation over $1.2 \to 5.3$\,s.}
\label{fig:s_gallery_6dof}
\end{figure*}

Figures~\ref{fig:s_gallery_nuscenes}--\ref{fig:s_gallery_6dof} showcase the visual quality, multimodal alignment, and broad scene diversity of four-step \system{}, spanning nighttime urban corridors, high-yaw nighttime turns, rainy wet-road reflections, dense multi-lane junctions, heavy commercial vehicles, four zero-shot nuPlan cities/rigs, and refined 6-DoF interactive 4D viewpoint sweeps (lateral, yaw, and elevation).

\subsection{Failure Case Analysis}
\noindent\textbf{Large Unobserved Disocclusions.} Large lateral camera offsets ($\ge 1.0$\,m) expose background surfaces absent from every past frame. Although the copy-gated refiner completes coherent structure in real time, fine unobserved textures inside large holes tend to appear smoother than offline heavy inpainters~\cite{suvorov2022lama}.

\parhead{Dynamic Object Geometry Misalignment.} Moving vehicles can exhibit stretching or silhouette duplication under novel viewpoints when predicted depth boundaries lag slightly behind RGB contours. Isolating dynamic primitives by timestamp and applying the past-dynamic veto $v_d$ eliminates stale motion trails, though residual errors already present in source depth persist.

\parhead{High-Curvature Long-Horizon Turns.} Over 16\,s rollouts involving rapid $90^\circ$ turns, newly revealed street geometry outside the initial conditioning view can gradually diverge from ground-truth scene layouts, motivating future multi-view causal extensions.\looseness-1

\parhead{Unbounded Session Memory.} While the rolling KV cache and four-keyframe fine appearance bank maintain constant working compute, persistent voxel storage grows linearly with traveled distance in unbounded sessions; spatial eviction policies are left for future deployment engineering.


\begin{thebibliography}{10}
\providecommand{\url}[1]{#1}
\csname url@samestyle\endcsname
\providecommand{\newblock}{\relax}
\providecommand{\bibinfo}[2]{#2}
\providecommand{\BIBentrySTDinterwordspacing}{\spaceskip=0pt\relax}
\providecommand{\BIBentryALTinterwordstretchfactor}{4}
\providecommand{\BIBentryALTinterwordspacing}{\spaceskip=\fontdimen2\font plus
\BIBentryALTinterwordstretchfactor\fontdimen3\font minus
  \fontdimen4\font\relax}
\providecommand{\BIBforeignlanguage}[2]{{%
\expandafter\ifx\csname l@#1\endcsname\relax
\typeout{** WARNING: IEEEtran.bst: No hyphenation pattern has been}%
\typeout{** loaded for the language `#1'. Using the pattern for}%
\typeout{** the default language instead.}%
\else
\language=\csname l@#1\endcsname
\fi
#2}}
\providecommand{\BIBdecl}{\relax}
\BIBdecl

\bibitem{li2025bevformerjournal}
Z.~Li \emph{et~al.}, ``{BEVFormer}: Learning bird's-eye-view representation
  from {LiDAR}-camera via spatiotemporal transformers,'' \emph{IEEE
  Transactions on Pattern Analysis and Machine Intelligence}, vol.~47, no.~3,
  2025.

\bibitem{li2026hierarchical}
B.~Li, J.~Deng, Y.~Sun, X.~Wang, X.~Jin, and W.~Zeng, ``Hierarchical context
  alignment with disentangled geometric and temporal modeling for semantic
  occupancy prediction,'' \emph{IEEE Transactions on Pattern Analysis and
  Machine Intelligence}, 2026.

\bibitem{li2025scaling}
B.~Li, X.~Jin, H.~Zhu, H.~Liu, R.~Li, J.~Guo, K.~Cai, C.~Ma, Y.~Jin, H.~Zhao,
  X.~Yang, and W.~Zeng, ``Scaling up occupancy-centric driving scene
  generation: Dataset and method,'' \emph{IEEE Transactions on Pattern Analysis
  and Machine Intelligence}, vol.~48, no.~10, pp. 12\,384--12\,400, 2026.

\bibitem{guo2021pointcloud}
Y.~Guo, H.~Wang, Q.~Hu, H.~Liu, L.~Liu, and M.~Bennamoun, ``Deep learning for
  {3D} point clouds: A survey,'' \emph{IEEE Transactions on Pattern Analysis
  and Machine Intelligence}, vol.~43, no.~12, pp. 4338--4364, 2021.

\bibitem{wang2024drivedreamer}
X.~Wang, Z.~Zhu, G.~Huang, X.~Chen, and J.~Lu, ``{DriveDreamer}: Towards
  real-world-driven world models for autonomous driving,'' in \emph{European
  Conference on Computer Vision (ECCV)}, ser. LNCS, vol. 15106, 2024, pp.
  55--72.

\bibitem{gao2024magicdrive}
R.~Gao, K.~Chen, B.~Xiao, L.~Hong, Z.~Li, and Q.~Xu, ``{MagicDrive}: Street
  view generation with diverse {3D} geometry control,'' in \emph{International
  Conference on Learning Representations (ICLR)}, 2024.

\bibitem{gao2025vista}
S.~Gao, J.~Yang, L.~Chen, K.~Chitta, Y.~Qiu, A.~Geiger, J.~Zhang, and H.~Li,
  ``Vista: A generalizable driving world model with high fidelity and versatile
  controllability,'' in \emph{Advances in Neural Information Processing Systems
  (NeurIPS)}, vol.~37, 2024, pp. 91\,560--91\,596.

\bibitem{hu2024drivingworld}
X.~Hu, M.~Jia, X.~Guo, Q.~Zhang, X.-X. Long, and W.~Yin, ``{DrivingWorld}:
  Constructing world model for autonomous driving via video {GPT},'' in
  \emph{International Conference on Pattern Recognition (ICPR)}, 2026.

\bibitem{zhang2025epona}
K.~Zhang, Z.~Tang, X.~Hu, X.~Pan, X.~Guo, Y.~Liu, J.~Huang, L.~Yuan, Q.~Zhang,
  X.-X. Long, X.~Cao, and W.~Yin, ``Epona: Autoregressive diffusion world model
  for autonomous driving,'' in \emph{IEEE/CVF International Conference on
  Computer Vision (ICCV)}, 2025, pp. 27\,220--27\,230.

\bibitem{li2025omninwm}
B.~Li, Z.~Ma, D.~Du, B.~Peng, Z.~Liang, Z.~Liu, X.~Guo, Z.~Zhu, C.~Ma, Y.~Jin,
  X.~Jin, H.~Zhao, and W.~Zeng, ``{OmniNWM}: Omniscient driving navigation
  world models,'' in \emph{European Conference on Computer Vision (ECCV)}, ser.
  LNCS, vol. 17028, 2026, pp. 187--208.

\bibitem{kim2021drivegan}
S.~W. Kim, J.~Philion, A.~Torralba, and S.~Fidler, ``{DriveGAN}: Towards a
  controllable high-quality neural simulation,'' in \emph{IEEE/CVF Conference
  on Computer Vision and Pattern Recognition (CVPR)}, 2021.

\bibitem{zhao2024drivedreamer2}
G.~Zhao, X.~Wang, Z.~Zhu, X.~Chen, G.~Huang, X.~Bao, and X.~Wang,
  ``{DriveDreamer-2}: {LLM}-enhanced world models for diverse driving video
  generation,'' \emph{arXiv preprint arXiv:2403.06845}, 2024.

\bibitem{gao2024magicdrivedit}
R.~Gao, K.~Chen, B.~Xiao, L.~Hong, Z.~Li, and Q.~Xu, ``{MagicDrive-V2}:
  High-resolution long video generation for autonomous driving with adaptive
  control,'' in \emph{IEEE/CVF International Conference on Computer Vision
  (ICCV)}, 2025.

\bibitem{li2025uniscene}
B.~Li, J.~Guo, H.~Liu, Y.~Zou, Y.~Ding, X.~Chen, H.~Zhu, F.~Tan, C.~Zhang,
  T.~Wang, S.~Zhou, L.~Zhang, X.~Qi, H.~Zhao, M.~Yang, W.~Zeng, and X.~Jin,
  ``{UniScene}: Unified occupancy-centric driving scene generation,'' in
  \emph{IEEE/CVF Conference on Computer Vision and Pattern Recognition (CVPR)},
  2025, pp. 11\,971--11\,981.

\bibitem{yang2025xscene}
Y.~Yang, A.~Liang, J.~Mei, Y.~Ma, Y.~Liu, and G.~H. Lee, ``{X-Scene}:
  Large-scale driving scene generation with high fidelity and flexible
  controllability,'' in \emph{Advances in Neural Information Processing Systems
  (NeurIPS)}, vol.~38, 2025.

\bibitem{basant2026omnidreams}
A.~Basant, A.~Kar, D.~Paschalidou, F.~Wei, F.~Ferroni \emph{et~al.}, ``{NVIDIA
  OmniDreams}: Real-time generative world model for closed-loop autonomous
  vehicle simulation,'' \emph{arXiv preprint arXiv:2606.03159}, 2026.

\bibitem{guo2025dist4d}
J.~Guo, Y.~Ding, X.~Chen, S.~Chen, B.~Li, Y.~Zou, X.~Lyu, F.~Tan, X.~Qi, Z.~Li,
  and H.~Zhao, ``{DiST-4D}: Disentangled spatiotemporal diffusion with metric
  depth for {4D} driving scene generation,'' in \emph{IEEE/CVF International
  Conference on Computer Vision (ICCV)}, 2025, pp. 27\,231--27\,241.

\bibitem{swerdlow2024bevcontrol}
A.~Swerdlow, R.~Xu, and B.~Zhou, ``Street-view image generation from a
  bird's-eye view layout,'' \emph{IEEE Robotics and Automation Letters}, 2024.

\bibitem{yang2023bevcontrol}
K.~Yang, E.~Ma, J.~Peng, Q.~Guo, D.~Lin, and K.~Yu, ``{BEVControl}: Accurately
  controlling street-view elements with multi-perspective consistency via {BEV}
  sketch layout,'' \emph{arXiv preprint arXiv:2308.01661}, 2023.

\bibitem{wang2024drivewm}
Y.~Wang, J.~He, L.~Fan, H.~Li, Y.~Chen, and Z.~Zhang, ``Driving into the
  future: Multiview visual forecasting and planning with world model for
  autonomous driving,'' in \emph{IEEE/CVF Conference on Computer Vision and
  Pattern Recognition (CVPR)}, 2024.

\bibitem{wen2024panacea}
Y.~Wen, Y.~Zhao, Y.~Liu, F.~Jia, Y.~Wang, C.~Luo, C.~Zhang, T.~Wang, X.~Sun,
  and X.~Zhang, ``Panacea: Panoramic and controllable video generation for
  autonomous driving,'' in \emph{IEEE/CVF Conference on Computer Vision and
  Pattern Recognition (CVPR)}, 2024.

\bibitem{hassan2025gem}
M.~Hassan, S.~Stapf, A.~Rahimi, P.~Rezende, Y.~Haghighi, D.~Br{\"u}ggemann,
  I.~Katircioglu, L.~Zhang, X.~Chen, S.~Saha \emph{et~al.}, ``{GEM}: A
  generalizable ego-vision multimodal world model for fine-grained ego-motion,
  object dynamics, and scene composition control,'' in \emph{IEEE/CVF
  Conference on Computer Vision and Pattern Recognition (CVPR)}, 2025, pp.
  22\,404--22\,415.

\bibitem{chen2025geodrive}
A.~Chen, W.~Zheng, Y.~Wang, X.~Zhang, K.~Zhan, P.~Jia, K.~Keutzer, and
  S.~Zhang, ``{GeoDrive}: {3D} geometry-informed driving world model with
  precise action control,'' \emph{arXiv preprint arXiv:2505.22421}, 2025.

\bibitem{mousakhan2025orbis}
A.~Mousakhan, S.~Mittal, S.~Galesso, K.~Farid, and T.~Brox, ``Orbis: Overcoming
  challenges of long-horizon prediction in driving world models,'' \emph{arXiv
  preprint arXiv:2507.13162}, 2025.

\bibitem{yang2025drivearena}
X.~Yang, L.~Wen, T.~Wei, Y.~Ma, J.~Mei, X.~Li, W.~Lei, D.~Fu, P.~Cai, M.~Dou
  \emph{et~al.}, ``{DriveArena}: A closed-loop generative simulation platform
  for autonomous driving,'' in \emph{IEEE/CVF International Conference on
  Computer Vision (ICCV)}, 2025, pp. 26\,933--26\,943.

\bibitem{liang2025worldlens}
A.~Liang, L.~Kong, T.~Yan, H.~Liu, W.~Yang, Z.~Huang, W.~Yin, J.~Zuo, Y.~Hu,
  D.~Zhu \emph{et~al.}, ``{WorldLens}: Full-spectrum evaluations of driving
  world models in real world,'' \emph{arXiv preprint arXiv:2512.10958}, 2025.

\bibitem{roldao2020lmscnet}
L.~Rold{\~a}o, R.~de~Charette, and A.~Verroust-Blondet, ``{LMSCNet}:
  Lightweight multiscale {3D} semantic completion,'' in \emph{International
  Conference on 3D Vision (3DV)}, 2020.

\bibitem{yan2021js3cnet}
X.~Yan, J.~Gao, J.~Li, R.~Zhang, Z.~Li, R.~Huang, and S.~Cui, ``Sparse single
  sweep {LiDAR} point cloud segmentation via learning contextual shape priors
  from scene completion,'' in \emph{AAAI Conference on Artificial Intelligence
  (AAAI)}, 2021.

\bibitem{cao2022monoscene}
A.-Q. Cao and R.~de~Charette, ``{MonoScene}: Monocular {3D} semantic scene
  completion,'' in \emph{IEEE/CVF Conference on Computer Vision and Pattern
  Recognition (CVPR)}, 2022, pp. 3991--4001.

\bibitem{huang2023tpvformer}
Y.~Huang, W.~Zheng, Y.~Zhang, J.~Zhou, and J.~Lu, ``Tri-perspective view for
  vision-based {3D} semantic occupancy prediction,'' in \emph{IEEE/CVF
  Conference on Computer Vision and Pattern Recognition (CVPR)}, 2023.

\bibitem{tang2024sparseocc}
P.~Tang, Z.~Wang, G.~Wang, J.~Zheng, X.~Ren, B.~Feng, and C.~Ma, ``{SparseOcc}:
  Rethinking sparse latent representation for vision-based semantic occupancy
  prediction,'' in \emph{IEEE/CVF Conference on Computer Vision and Pattern
  Recognition (CVPR)}, 2024, pp. 15\,035--15\,044.

\bibitem{li2024bridging}
B.~Li, Y.~Sun, Z.~Liang, D.~Du, Z.~Zhang, X.~Wang, Y.~Wang, X.~Jin, and
  W.~Zeng, ``Bridging stereo geometry and {BEV} representation with reliable
  mutual interaction for semantic scene completion,'' in \emph{International
  Joint Conference on Artificial Intelligence (IJCAI)}, 2024.

\bibitem{li2024htcl}
B.~Li, J.~Deng, W.~Zhang, Z.~Liang, D.~Du, X.~Jin, and W.~Zeng, ``Hierarchical
  temporal context learning for camera-based semantic scene completion,'' in
  \emph{European Conference on Computer Vision (ECCV)}, ser. LNCS, vol. 15062,
  2024, pp. 131--148.

\bibitem{zheng2023occworld}
W.~Zheng, W.~Chen, Y.~Huang, B.~Zhang, Y.~Duan, and J.~Lu, ``{OccWorld}:
  Learning a {3D} occupancy world model for autonomous driving,'' \emph{arXiv
  preprint arXiv:2311.16038}, 2023.

\bibitem{wang2024occgen}
G.~Wang, Z.~Wang, P.~Tang, J.~Zheng, X.~Ren, B.~Feng, and C.~Ma, ``{OccGen}:
  Generative multi-modal {3D} occupancy prediction for autonomous driving,''
  \emph{arXiv preprint arXiv:2404.15014}, 2024.

\bibitem{lu2023wovogen}
J.~Lu, Z.~Huang, Z.~Yang, J.~Zhang, and L.~Zhang, ``{WoVoGen}: World
  volume-aware diffusion for controllable multi-camera driving scene
  generation,'' in \emph{European Conference on Computer Vision (ECCV)}, 2024.

\bibitem{li2025occscene}
B.~Li, X.~Jin, J.~Wang, Y.~Shi, Y.~Sun, X.~Wang, Z.~Ma, B.~Xie, C.~Ma, X.~Yang,
  and W.~Zeng, ``{OccScene}: Semantic occupancy-based cross-task mutual
  learning for {3D} scene generation,'' \emph{IEEE Transactions on Pattern
  Analysis and Machine Intelligence}, 2025.

\bibitem{guo2025genesis}
X.~Guo, Z.~Wu, K.~Xiong, Z.~Xu, L.~Zhou, G.~Xu, S.~Xu, H.~Sun, B.~Wang, G.~Chen
  \emph{et~al.}, ``Genesis: Multimodal driving scene generation with
  spatio-temporal and cross-modal consistency,'' \emph{arXiv preprint
  arXiv:2506.07497}, 2025.

\bibitem{liang2026unifuture}
D.~Liang \emph{et~al.}, ``{UniFuture}: A {4D} driving world model for future
  generation and perception,'' in \emph{IEEE International Conference on
  Robotics and Automation (ICRA)}, 2026.

\bibitem{zhou2025hermes}
X.~Zhou, D.~Liang, S.~Tu, X.~Chen, Y.~Ding, D.~Zhang, F.~Tan, H.~Zhao, and
  X.~Bai, ``{HERMES}: A unified self-driving world model for simultaneous {3D}
  scene understanding and generation,'' \emph{arXiv preprint arXiv:2501.14729},
  2025.

\bibitem{lipman2023flow}
Y.~Lipman, R.~T.~Q. Chen, H.~Ben-Hamu, M.~Nickel, and M.~Le, ``Flow matching
  for generative modeling,'' in \emph{International Conference on Learning
  Representations (ICLR)}, 2023.

\bibitem{esser2024scaling}
P.~Esser \emph{et~al.}, ``Scaling rectified flow transformers for
  high-resolution image synthesis,'' in \emph{International Conference on
  Machine Learning (ICML)}, 2024.

\bibitem{kong2024hunyuanvideo}
W.~Kong \emph{et~al.}, ``{HunyuanVideo}: A systematic framework for large video
  generative models,'' \emph{arXiv preprint arXiv:2412.03603}, 2024.

\bibitem{salimans2022progressive}
T.~Salimans and J.~Ho, ``Progressive distillation for fast sampling of
  diffusion models,'' in \emph{International Conference on Learning
  Representations (ICLR)}, 2022.

\bibitem{song2023consistency}
Y.~Song, P.~Dhariwal, M.~Chen, and I.~Sutskever, ``Consistency models,'' in
  \emph{International Conference on Machine Learning (ICML)}, 2023.

\bibitem{luo2023lcm}
S.~Luo \emph{et~al.}, ``Latent consistency models: Synthesizing high-resolution
  images with few-step inference,'' \emph{arXiv preprint arXiv:2310.04378},
  2023.

\bibitem{yin2024dmd}
T.~Yin \emph{et~al.}, ``One-step diffusion with distribution matching
  distillation,'' in \emph{IEEE/CVF Conference on Computer Vision and Pattern
  Recognition (CVPR)}, 2024.

\bibitem{gu2026anyflow}
Y.~Gu, G.~Fang, Y.~Jiang, W.~Mao, S.~Han, H.~Cai, and M.~Z. Shou, ``{AnyFlow}:
  Any-step video diffusion model with on-policy flow map distillation,''
  \emph{arXiv preprint arXiv:2605.13724}, 2026.

\bibitem{bengio2015scheduled}
S.~Bengio, O.~Vinyals, N.~Jaitly, and N.~Shazeer, ``Scheduled sampling for
  sequence prediction with recurrent neural networks,'' in \emph{Advances in
  Neural Information Processing Systems (NeurIPS)}, vol.~28, 2015.

\bibitem{chen2025diffusionforcing}
B.~Chen \emph{et~al.}, ``Diffusion forcing: Next-token prediction meets
  full-sequence diffusion,'' in \emph{Advances in Neural Information Processing
  Systems (NeurIPS)}, vol.~37, 2024, pp. 24\,081--24\,125.

\bibitem{huang2025selfforcing}
X.~Huang, Z.~Li, G.~He, M.~Zhou, and E.~Shechtman, ``Self forcing: Bridging the
  train-test gap in autoregressive video diffusion,'' in \emph{Advances in
  Neural Information Processing Systems (NeurIPS)}, vol.~38, 2025.

\bibitem{yang2026representation}
J.~Yang, Z.~Geng, X.~Ju, Y.~Tian, and Y.~Wang, ``Representation {Fr\'echet}
  loss for visual generation,'' \emph{arXiv preprint arXiv:2604.28190}, 2026.

\bibitem{yu2020gradient}
T.~Yu, S.~Kumar, A.~Gupta, S.~Levine, K.~Hausman, and C.~Finn, ``Gradient
  surgery for multi-task learning,'' in \emph{Advances in Neural Information
  Processing Systems (NeurIPS)}, vol.~33, 2020.

\bibitem{bahmani2024vd3d}
S.~Bahmani, I.~Skorokhodov, A.~Siarohin, W.~Menapace, G.~Qian, M.~Vasilkovsky,
  H.-Y. Lee, C.~Wang, J.~Zou, A.~Tagliasacchi \emph{et~al.}, ``{VD3D}: Taming
  large video diffusion transformers for {3D} camera control,'' \emph{arXiv
  preprint arXiv:2407.12781}, 2024.

\bibitem{he2024cameractrl}
H.~He, Y.~Xu, Y.~Guo, G.~Wetzstein, B.~Dai, H.~Li, and C.~Yang, ``{CameraCtrl}:
  Enabling camera control for text-to-video generation,'' \emph{arXiv preprint
  arXiv:2404.02101}, 2024.

\bibitem{he2025cameractrl}
H.~He, C.~Yang, S.~Lin, Y.~Xu, M.~Wei, L.~Gui, Q.~Zhao, G.~Wetzstein, L.~Jiang,
  and H.~Li, ``{CameraCtrl II}: Dynamic scene exploration via camera-controlled
  video diffusion models,'' \emph{arXiv preprint arXiv:2503.10592}, 2025.

\bibitem{xu2024camco}
D.~Xu, W.~Nie, C.~Liu, S.~Liu, J.~Kautz, Z.~Wang, and A.~Vahdat, ``{CamCo}:
  Camera-controllable {3D}-consistent image-to-video generation,'' \emph{arXiv
  preprint arXiv:2406.02509}, 2024.

\bibitem{hou2024training}
C.~Hou, G.~Wei, Y.~Zeng, and Z.~Chen, ``Training-free camera control for video
  generation,'' \emph{arXiv preprint arXiv:2406.10126}, 2024.

\bibitem{wang2024motionctrl}
Z.~Wang, Z.~Yuan, X.~Wang, Y.~Li, T.~Chen, M.~Xia, P.~Luo, and Y.~Shan,
  ``{MotionCtrl}: A unified and flexible motion controller for video
  generation,'' in \emph{ACM SIGGRAPH 2024 Conference Papers}, 2024, pp. 1--11.

\bibitem{bai2025recammaster}
J.~Bai, M.~Xia, X.~Fu, X.~Wang, L.~Mu, J.~Cao, Z.~Liu, H.~Hu, X.~Bai, P.~Wan
  \emph{et~al.}, ``{ReCamMaster}: Camera-controlled generative rendering from a
  single video,'' \emph{arXiv preprint arXiv:2503.11647}, 2025.

\bibitem{zhang2024cameras}
J.~Y. Zhang, A.~Lin, M.~Kumar, T.-H. Yang, D.~Ramanan, and S.~Tulsiani,
  ``Cameras as rays: Pose estimation via ray diffusion,'' \emph{arXiv preprint
  arXiv:2402.14817}, 2024.

\bibitem{li2025cameras}
R.~Li, B.~Yi, J.~Liu, H.~Gao, Y.~Ma, and A.~Kanazawa, ``Cameras as relative
  positional encoding,'' \emph{arXiv preprint arXiv:2507.10496}, 2025.

\bibitem{jin2025posepilot}
B.~Jin, W.~Li, B.~Yang, Z.~Zhu, J.~Jiang, H.-a. Gao, H.~Sun, K.~Zhan, H.~Hu,
  X.~Zhang, P.~Jia, and H.~Zhao, ``{PosePilot}: Steering camera pose for
  generative world models with self-supervised depth,'' \emph{arXiv preprint
  arXiv:2505.01729}, 2025.

\bibitem{schonberger2016structure}
J.~L. Schonberger and J.-M. Frahm, ``Structure-from-motion revisited,'' in
  \emph{IEEE Conference on Computer Vision and Pattern Recognition (CVPR)},
  2016, pp. 4104--4113.

\bibitem{mildenhall2020nerf}
B.~Mildenhall, P.~P. Srinivasan, M.~Tancik, J.~T. Barron, R.~Ramamoorthi, and
  R.~Ng, ``{NeRF}: Representing scenes as neural radiance fields for view
  synthesis,'' in \emph{European Conference on Computer Vision (ECCV)}, 2020.

\bibitem{kerbl2023gaussian}
B.~Kerbl, G.~Kopanas, T.~Leimk{\"u}hler, and G.~Drettakis, ``{3D} {Gaussian}
  splatting for real-time radiance field rendering,'' \emph{ACM Transactions on
  Graphics}, vol.~42, no.~4, 2023.

\bibitem{jin2024lvsm}
H.~Jin, H.~Jiang, H.~Tan, K.~Zhang, S.~Bi, T.~Zhang, F.~Luan, N.~Snavely, and
  Z.~Xu, ``{LVSM}: A large view synthesis model with minimal {3D} inductive
  bias,'' \emph{arXiv preprint arXiv:2410.17242}, 2024.

\bibitem{jiang2025rayzer}
H.~Jiang, H.~Tan, P.~Wang, H.~Jin, Y.~Zhao, S.~Bi, K.~Zhang, F.~Luan,
  K.~Sunkavalli, Q.~Huang \emph{et~al.}, ``{RayZer}: A self-supervised large
  view synthesis model,'' \emph{arXiv preprint arXiv:2505.00702}, 2025.

\bibitem{li2025rig3r}
S.~Li, P.~Kachana, P.~Chidananda, S.~Nair, Y.~Furukawa, and M.~Brown,
  ``{Rig3R}: Rig-aware conditioning for learned {3D} reconstruction,''
  \emph{arXiv preprint arXiv:2506.02265}, 2025.

\bibitem{zhou2024hugsim}
H.~Zhou, L.~Lin, J.~Wang, Y.~Lu, D.~Bai, B.~Liu, Y.~Wang, A.~Geiger, and
  Y.~Liao, ``{HugSim}: A real-time, photo-realistic and closed-loop simulator
  for autonomous driving,'' \emph{arXiv preprint arXiv:2412.01718}, 2024.

\bibitem{schneider2025atlas}
J.~P. Schneider, P.~S. Bisht, I.~Chugunov, A.~Kolb, M.~Moeller, and F.~Heide,
  ``Neural atlas graphs for dynamic scene decomposition and editing,''
  \emph{arXiv preprint arXiv:2509.16336}, 2025.

\bibitem{song2025coda}
R.~Song, C.~Liang, Y.~Xia, W.~Zimmer, H.~Cao, H.~Caesar, A.~Festag, and
  A.~Knoll, ``{CoDa-4DGS}: Dynamic {Gaussian} splatting with context and
  deformation awareness for autonomous driving,'' \emph{arXiv preprint
  arXiv:2503.06744}, 2025.

\bibitem{xu2025ad}
J.~Xu, K.~Deng, Z.~Fan, S.~Wang, J.~Xie, and J.~Yang, ``{AD-GS}: Object-aware
  {B}-spline {Gaussian} splatting for self-supervised autonomous driving,''
  \emph{arXiv preprint arXiv:2507.12137}, 2025.

\bibitem{mao2024dreamdrive}
J.~Mao, B.~Li, B.~Ivanovic, Y.~Chen, Y.~Wang, Y.~You, C.~Xiao, D.~Xu,
  M.~Pavone, and Y.~Wang, ``{DreamDrive}: Generative {4D} scene modeling from
  street view images,'' in \emph{IEEE International Conference on Robotics and
  Automation (ICRA)}, 2025.

\bibitem{lu2025infinicube}
Y.~Lu, X.~Ren, J.~Yang, T.~Shen, Z.~Wu, J.~Gao, Y.~Wang, S.~Chen, M.~Chen,
  S.~Fidler, and J.~Huang, ``{InfiniCube}: Unbounded and controllable dynamic
  {3D} driving scene generation with world-guided video models,'' in
  \emph{IEEE/CVF International Conference on Computer Vision (ICCV)}, 2025.

\bibitem{wang2024stag}
L.~Wang, W.~Zheng, D.~Du, Y.~Zhang, Y.~Ren, H.~Jiang, Z.~Cui, H.~Yu, J.~Zhou,
  J.~Lu \emph{et~al.}, ``{STAG-1}: Towards realistic {4D} driving simulation
  with video generation model,'' \emph{arXiv preprint arXiv:2412.05280}, 2024.

\bibitem{liu2025wanderland}
X.~Liu, J.~Li, Y.~Deng, R.~Chen, Y.~Zhang, Y.~Ma, L.~Guo, Y.~Li, J.~Zhang, and
  C.~Feng, ``Wanderland: Geometrically grounded simulation for open-world
  embodied {AI},'' \emph{arXiv preprint arXiv:2511.20620}, 2025.

\bibitem{ni2025recondreamer}
C.~Ni, G.~Zhao, X.~Wang, Z.~Zhu, W.~Qin, G.~Huang, C.~Liu, Y.~Chen, Y.~Wang,
  X.~Zhang \emph{et~al.}, ``{ReconDreamer}: Crafting world models for driving
  scene reconstruction via online restoration,'' in \emph{IEEE/CVF Conference
  on Computer Vision and Pattern Recognition (CVPR)}, 2025, pp. 1559--1569.

\bibitem{zhao2025recondreamer++}
G.~Zhao, X.~Wang, C.~Ni, Z.~Zhu, W.~Qin, G.~Huang, and X.~Wang,
  ``{ReconDreamer++}: Harmonizing generative and reconstructive models for
  driving scene representation,'' \emph{arXiv preprint arXiv:2503.18438}, 2025.

\bibitem{yang2025drivingview}
Z.~Yang, Z.~Pan, Y.~Yang, X.~Zhu, and L.~Zhang, ``Driving view synthesis on
  free-form trajectories with generative prior,'' in \emph{IEEE/CVF
  International Conference on Computer Vision (ICCV)}, 2025.

\bibitem{bertalmio2000inpainting}
M.~Bertalm{\'i}o, G.~Sapiro, V.~Caselles, and C.~Ballester, ``Image
  inpainting,'' in \emph{ACM SIGGRAPH}, 2000.

\bibitem{telea2004image}
A.~Telea, ``An image inpainting technique based on the fast marching method,''
  \emph{Journal of Graphics Tools}, vol.~9, no.~1, pp. 23--34, 2004.

\bibitem{suvorov2022lama}
R.~Suvorov, E.~Logacheva, A.~Mashikhin, A.~Remizova, A.~Ashukha, A.~Silvestrov,
  N.~Kong, H.~Goka, K.~Park, and V.~Lempitsky, ``Resolution-robust large mask
  inpainting with {Fourier} convolutions,'' in \emph{IEEE/CVF Winter Conference
  on Applications of Computer Vision (WACV)}, 2022, pp. 2149--2159.

\bibitem{liu2022convnext}
Z.~Liu, H.~Mao, C.-Y. Wu, C.~Feichtenhofer, T.~Darrell, and S.~Xie, ``A
  {ConvNet} for the 2020s,'' in \emph{IEEE/CVF Conference on Computer Vision
  and Pattern Recognition (CVPR)}, 2022, pp. 11\,976--11\,986.

\bibitem{simeoni2025dinov3}
O.~Sim{\'e}oni, H.~V. Vo, M.~Seitzer, F.~Baldassarre, M.~Oquab, C.~Jose,
  V.~Khalidov \emph{et~al.}, ``{DINOv3},'' \emph{arXiv preprint
  arXiv:2508.10104}, 2025.

\bibitem{wei2023surroundocc}
Y.~Wei, L.~Zhao, W.~Zheng, Z.~Zhu, J.~Zhou, and J.~Lu, ``{SurroundOcc}:
  Multi-camera {3D} occupancy prediction for autonomous driving,'' in
  \emph{IEEE/CVF International Conference on Computer Vision (ICCV)}, 2023, pp.
  21\,729--21\,740.

\bibitem{caesar2020nuscenes}
H.~Caesar \emph{et~al.}, ``{nuScenes}: A multimodal dataset for autonomous
  driving,'' in \emph{IEEE/CVF Conference on Computer Vision and Pattern
  Recognition (CVPR)}, 2020.

\bibitem{caesar2021nuplan}
H.~Caesar, J.~Kabzan, K.~S. Tan, W.~K. Fong, E.~Wolff, A.~Lang, L.~Fletcher,
  O.~Beijbom, and S.~Omari, ``{nuPlan}: A closed-loop {ML}-based planning
  benchmark for autonomous vehicles,'' \emph{arXiv preprint arXiv:2106.11810},
  2021.

\bibitem{heusel2017gans}
M.~Heusel, H.~Ramsauer, T.~Unterthiner, B.~Nessler, and S.~Hochreiter, ``{GANs}
  trained by a two time-scale update rule converge to a local {Nash}
  equilibrium,'' in \emph{Advances in Neural Information Processing Systems
  (NeurIPS)}, 2017.

\bibitem{unterthiner2018fvd}
T.~Unterthiner, S.~van Steenkiste, K.~Kurach, R.~Marinier, M.~Michalski, and
  S.~Gelly, ``Towards accurate generative models of video: A new metric and
  challenges,'' \emph{arXiv preprint arXiv:1812.01717}, 2018.

\bibitem{zhang2018lpips}
R.~Zhang, P.~Isola, A.~A. Efros, E.~Shechtman, and O.~Wang, ``The unreasonable
  effectiveness of deep features as a perceptual metric,'' in \emph{IEEE/CVF
  Conference on Computer Vision and Pattern Recognition (CVPR)}, 2018, pp.
  586--595.

\bibitem{mittal2026orbis2}
S.~Mittal, A.~Mousakhan, S.~Galesso, K.~Farid, J.~Dienert, R.~Sahay, and
  T.~Brox, ``{Orbis 2}: A hierarchical world model for driving,'' \emph{arXiv
  preprint arXiv:2607.15898}, 2026.

\bibitem{yang2024predictive}
J.~Yang, S.~Gao, Y.~Qiu, L.~Chen, T.~Li, B.~Dai, K.~Chitta, P.~Wu, J.~Zeng,
  P.~Luo, J.~Zhang, A.~Geiger, Y.~Qiao, and H.~Li, ``Generalized predictive
  model for autonomous driving,'' in \emph{IEEE/CVF Conference on Computer
  Vision and Pattern Recognition (CVPR)}, 2024.

\bibitem{yang2024dav2}
L.~Yang, B.~Kang, Z.~Huang, Z.~Zhao, X.~Xu, J.~Feng, and H.~Zhao, ``Depth
  anything {V2},'' in \emph{Advances in Neural Information Processing Systems
  (NeurIPS)}, 2024.

\bibitem{xie2021segformer}
E.~Xie, W.~Wang, Z.~Yu, A.~Anandkumar, J.~M. Alvarez, and P.~Luo,
  ``{SegFormer}: Simple and efficient design for semantic segmentation with
  transformers,'' in \emph{Advances in Neural Information Processing Systems
  (NeurIPS)}, 2021.

\end{thebibliography}
\end{document}